\PassOptionsToPackage{nosubfloats}{jmlrutils}
\PassOptionsToPackage{dvipsnames}{xcolor}

\documentclass[11pt]{jmlr}
\setcitestyle{numbers,square}
\definecolor{linkgreen}{RGB}{100,140,110}

\hypersetup{
    colorlinks=true,
    linkcolor=linkgreen,
    citecolor=linkgreen,
    urlcolor=linkgreen,
    filecolor=linkgreen
}

\let\clearauthor\author

\makeatletter
\renewcommand*{\ps@jmlrtps}{%
  \ps@plain
  \def\@oddhead{%
    \hfil\small\itshape
    Preprint. Currently under review.
    \hfil
  }%
  \let\@evenhead\@oddhead
}
\makeatother

\title[Survival Meta-Learning for Time-to-Event Treatment Effect]{Survival Meta-Learning for Time-to-Event Treatment Effect: A Theory-to-Practice Blueprint}

\usepackage{times}
\usepackage{tikz}
\usetikzlibrary{matrix}
\usetikzlibrary{arrows.meta, positioning}
\usepackage{subcaption}
\usepackage[dvipsnames]{xcolor}
\usepackage{dsfont}
\usepackage[T1]{fontenc}
\usepackage{float}
\usepackage{wrapfig}

\usepackage{booktabs,longtable,array}
\usepackage{pdflscape} 

\clearauthor{%
 \Name{Marco Barbero-Mota} 
 \thanks{Work done while interning at Ekimetrics Eki.Lab.}
 \Email{marco.barbero.mota@vanderbilt.edu}\\
 \addr Vanderbilt University Medical Center
 \\Department of Biomedical Informatics\\ Nashville, TN, USA
 \AND
 \Name{Audrey Poinsot} \Email{audrey.poinsot@ekimetrics.com}\\
 \addr Ekimetrics\\
 Eki.Lab\\
 Paris, France
}

\begin{document}

\maketitle

\begin{abstract} 
Knowing how a treatment changes the timing of an event, such as relapse, death, or churn, is what practitioners need to decide whom to treat and when. Survival meta-learners, which combine survival data fitting procedures with causal meta-learning strategies, have become a natural way to answer these questions by estimating how the treatment effect on time-to-event outcomes varies across individuals. 
Yet the number of possible combinations of survival data adaptation, meta-learning, and machine learning algorithms constituting survival meta-learners grows rapidly while no common formalism exists.
As a result, it is unclear which assumptions each choice brings, which component should be swapped to better fit the realistic assumptions of the studied use case, and which combinations remain unexplored. 
This work bridges this gap for the static treatment setting by introducing a modular taxonomy of survival meta-learners. 
From this taxonomy, we derive a step-by-step blueprint to build new survival meta-learners together with their identification assumptions. Finally, we provide theoretical and empirical arguments for adopting Survival Stacking as the default configuration, since it enables practitioners to use state-of-the machine learning architectures without bespoke survival adaptations.
\end{abstract}

\begin{keywords}
  Causal Inference; Survival Analysis; Meta-Learning; Time-to-Event Treatment Effect.
\end{keywords}

\section{Introduction}\label{sec:intro}

Causal survival models combine survival analysis and causal reasoning to answer causal questions relative to time-to-event outcomes, critical information for practitioners deciding whom to treat and when. A common query of interest is time-to event treatment effect heterogeneity, 
the analogue of the Heterogeneous and Conditional Average Treatment Effect in time-agnostic analyses, often successfully estimated with meta-learning algorithms \citep{kunzel_metalearners_2019,zhao2019uplift,jacob2021cate,sechidis2025using}. 
Hence, survival meta-learners, combining survival data fitting procedures and meta-learning approaches, emerged as a natural technique to estimate time-to-event treatment effect \citep{xu2023treatment,bo2024meta}. 

Nevertheless, time-to-event treatment effect estimation with meta learners can be challenging \citep{xu2023principled}, in part because the number of possible combinations of censoring strategy, meta-learning algorithm and nuisance models is large. As a result, despite their promising potential, demonstrated by real-world applications \citep{bo2025evaluating,noroozizadeh2025impact}, the lack of a unified and structured presentation of survival meta-learners hinders their full exploitation.

More specifically, three challenges arise. 
The lack of a formal categorization of survival meta-learning brings to major limitations. First, it makes comparisons confusing, both in terms of architecture and identification guarantees. 
Second, the lack of categorization implicitly frames model selection as a single choice of a whole survival meta-learner with its assumptions and identification guarantees. A structured set of narrower choices, combined into one survival meta-learner, would instead help practitioners understand where each assumption comes from. 
Third, the difficult navigation between possible combinations obstructs the identification of new survival meta-learners. For instance, to the best of our knowledge, no work has combined a model-agnostic meta-learner based on the instrumental variable (IV) criterion, such as DR-IV \citep{syrgkanis2019machine}, with a survival model to handle censoring.

In this work, we take a concrete step toward addressing these concerns.
Our contribution is three-fold.
First, we propose a taxonomy of survival meta-learners along two dimensions: the class of survival data fitting procedure, and the class of meta-learner (Section \ref{sec:taxonomy}). It brings clarity on model architecture and implicit assumptions and facilitates comparison and selection of survival meta-learners.
Second, we derive a step-by-step blueprint from the proposed taxonomy to build new survival meta-learners together with their identification guarantees and required assumptions (Section \ref{sec:using_taxonomy}).
Third, we provide theoretical (Section \ref{sec:surv_meta_learning}) and empirical\footnote{The code is available in the supplementary materials.} (Section \ref{sec:experiments}) arguments for adopting Survival Stacking as a default framework for developing survival meta-learners. This approach facilitates the implementation and evaluation of survival meta-learners using newly developed machine learning architectures, without requiring explicit survival-specific adaptations, while reducing code maintenance overhead.

Although our definition of survival meta-learners is broad, we restrict the scope of this work to time-to-event treatment heterogeneity estimation in the common static treatment setting \citep{hernan_causal_2023}. We focus on future outcome evolution 
under treatment assignment at a fixed landmark time, so that relationships among treatment, baseline covariates, mediators, colliders, and hidden confounders are represented by a time-invariant causal graph. We do not model time-varying treatments or post-intervention covariate processes, although we allow treatment effects to vary across time horizons.

\section{Related Work}\label{sec:related_work}

Survival analysis models the time until an event of interest occurs, such as patient relapse or customer churn \citep{van2004customer,pui2014revised}. Each sample combines static covariates with a possibly censored event time. Nowadays, classical estimators \citep{cox1972regression,cupples1988comparison,kohler2002prediction,ishwaran2010consistency} are routinely applied in various domains such as healthcare and marketing \citep{routh2021estimating,rahman2024ibm,jin2025comparing,reddavid2025dynamic}. Recently the field has moved in different directions. Survival stacking (SS)\footnote{Before the popularization groundwork by \citet{craig_survival_2021} for SS, related approaches were described as transformations of time-to-event data from wide to long format \citep{wu1979comparison,allison1982discrete, cupples1988comparison,Polley2011,stitelman2010collaborative}.} \citep{craig_survival_2021,craig_review_2025} reformulates survival analysis as a classification problem, enabling the use of any off-the-shelf probabilistic classifier to estimate survival curves with Fisher consistency guarantees. Deep learning approaches \citep{lee2018deephit,wang2022survtrace,wiegrebe_deep_2024} learn flexible event-time distributions. More recently, survival foundation models \citep{da2026tabular,bohm2026survpfn} have been proposed to pre-train on large collections of time-to-event data.
Another new direction in the field is the consideration of causal reasoning rather than purely predictive analyses. Indeed, predicting when an event will occur is not sufficient to know whether and how to intervene on a system to optimize the time to event outcome. Decisions require estimating what would happen under treatment versus no treatment \citep{pearl_causality_2009}. Many estimators of treatment effects on time-to-event outcomes have therefore been proposed \citep{tabib2020non,henderson2020individualized,curth2021survite,cui2023estimating,meir2025heterogeneous}. Several of them build on meta-learners \citep{xu2023treatment,bo2024meta,frauen2026orthogonal}.

Meta-learners are model-agnostic methods decomposing treatment effect estimation to predictive supervised learning subproblems \citep{kunzel_metalearners_2019}. They have been extensively analyzed for time-agnostic analyses \citep{knaus2021machine,curth2021nonparametric,acharki2023comparison,curth2023search,zhao2026meta} and applied in diverse domains \citep{zhao2019uplift,jacob2021cate,sechidis2025using,jackson2025towards}. This success motivated their application to survival analysis creating a new class of methods: survival meta-learners which combine survival models with meta-learners \citep{xu2023treatment,bo2024meta}. Survival meta-learners have since been used to study the effect heterogeneity of dabigatran in patients with atrial fibrillation \citep{xu2023principled}, pediatric asthma care during the Covid-19 pandemic \citep{bo2025evaluating}, and the impact of medication non-adherence in patients with schizophrenia \citep{noroozizadeh2025impact}. Survival meta-learners have been shown to be generally competitive relative to more specialized and complex causal survival methods, despite their comparatively simple and modular construction in simulated data benchmark studies \citep{noroozizadeh2026survhte}.

Survival meta-learners can combine different censoring strategy, meta-
learning algorithm and nuisance models. As a result, the number of possible combinations is large. Without a structured taxonomy, choosing one survival meta-learner over another can be challenging. Two works have started to address this gap. \cite{bo2024meta} compare two meta-learners, each paired with three survival models, to provide practical guidelines. Their empirical findings are useful for the community, but this small subset of survival meta-learners limits the generalization of the derived conclusions. \cite{xu2023treatment} review part of the meta-learner literature and give concrete guidance for estimating treatment effects on time-to-event outcomes. Their review, however, rests on fixed design choices. It uses Inverse Probability of Censoring Weights (IPCW) as the only censoring adjustment. It defines the outcome as the indicator of survival beyond a given time, which discards the treatment effect curve over time. It also covers only meta-learners based on the backdoor criterion. These restrictions prevent their work from serving as a general taxonomy. 
To the best of our knowledge, no existing work organizes survival meta-learners under a structured and general taxonomy. This paper fills this gap.

\section{Survival Meta-Learning}\label{sec:surv_meta_learning}

\subsection{Problem Definition \& Notations}\label{sec:pb_def}

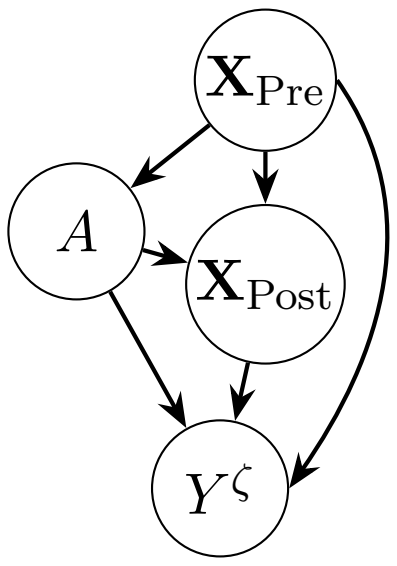
\begin{wrapfigure}{r}{0.16\textwidth}
\vspace{-75pt}
\begin{tikzpicture}[
    >=Stealth,
    node distance=1cm,
    every node/.style={font=\normalsize},
    var/.style={draw, circle, inner sep=0.75pt, minimum size= 9mm},
    arr/.style={->,  thick}
]

\node[var] (pre) at (0,2) {$\mathbf{X}_{\mathrm{Pre}}$};
\node[var] (a) at (-1.25,1) {$A$};
\node[var] (post) at (0,0.65) {$\mathbf{X}_{\mathrm{Post}}$};
\node[var] (y) at (-0.3,-0.7) {$Y^\zeta$};

\draw[arr] (pre) -- (a);
\draw[arr] (pre) -- (post);
\draw[arr] (a) -- (post);
\draw[arr] (a) -- (y);
\draw[arr] (post) -- (y);

\draw[arr] (pre.east) to[out=-55,in=55,looseness=1.0] (y.east);

\end{tikzpicture}
\caption{$\mathcal{G}$}
\label{fig:causal_graph}
\vspace{-15pt}
\end{wrapfigure}
We use uppercase letters (e.g., \(X\)) for random variables, lowercase letters (e.g., \(x\)) for realizations and boldface (e.g., \(\mathbf{X}, \mathbf{x}\)) for collections of variables and their realizations. We use \(\mathbb{P}\) for probability, \(\mathbb{E}\) for expectation and $\zeta \in \mathbb R^+$ for discrete time horizons.
We use the definitions of \cite{pearl_causality_2009} of a Structural Causal Model (SCM), a causal graph, an intervention, and identifiability.

In this work, we discuss the problem of time-to-effect treatment heterogeneity estimation in the common static treatment setting. In other words, we are interested in assessing how an intervention taken at a given landmark time impacts the probability that the event of interest occurs in the future. 
We therefore assume that the studied system can be represented by an
SCM $\mathcal{M}$ composed of $\{A,\mathbf{X},Y^{\zeta}\}$ endogenous variables respectively the binary\footnote{For the stake of clarity, we consider a binary treatment. However, all the analyses of this work can be directly extended to any finite discrete treatment variable.} treatment $A \in \{0,1\}$ at time $\zeta=0$, the set of covariates $\mathbf{X} \in \mathbb{R}^d$ with $d \in \mathbb{N}$ at time $\zeta=0$, and the binary outcome $Y^{\zeta} \in \{0,1\}$ indicating whether the event already occurred at time $\zeta$.
In addition, we assume the set of covariates can be split into two subsets pre-treatment and post-treatment (but pre-outcome) covariates respectively denoted $\mathbf{X}_{\text{Pre}}$ and $\mathbf{X}_{\text{Post}}$ with $\mathbf{X}_{\text{Pre}} \cup \mathbf{X}_{\text{Post}} = \mathbf{X}$ and $\mathbf{X}_{\text{Pre}} \cap \mathbf{X}_{\text{Post}} = \emptyset$. 
Note that no assumption regarding the absence of hidden confounders has yet been made. However, if such an assumption would be taken, the resulting causal graph $\mathcal{G}$ of $\mathcal{M}$ would be 
represented in Figure \ref{fig:causal_graph}.

\begin{wrapfigure}{r}{0.38\textwidth}
    \centering
    \vspace{-20pt}
    \begin{tikzpicture}[
      font=\small,
      cell/.style={draw=gray!55, minimum width=0.37cm,
                   minimum height=0.35cm, inner sep=0pt},
      zero/.style={cell, fill=blue!10},
      one/.style={cell, fill=green!18},
      missing/.style={draw=none, fill=none, inner sep=0pt}
    ]
    \matrix (m) [
      matrix of nodes,
      nodes in empty cells,
      ampersand replacement=\&,
      column sep=1pt,
      row sep=2pt,
      column 1/.style={nodes={draw=none, anchor=east}}
    ] {
     \& $\zeta_0$ \& $\zeta_1$ \& $\zeta_2$ \\
     Event: $\delta = 1, t = \zeta_1$ \& |[zero]|0 \& |[one]|1
           \& |[one]|1 \\
     Event-free: $\delta = 0$, $c$ $=\zeta_2$ \& |[zero]|0 \& |[zero]|0
                \& |[zero]|0 \\
     Censored: $\delta = 0, c = \zeta_1$ \& |[zero]|0 \& |[missing]|? 
              \& |[missing]|? \\
    };
    \end{tikzpicture}
    \caption{The three scenarios for the realization of the outcome $Y^{\zeta}$}\label{fig:censoring} 
\end{wrapfigure}
We denote $T \in \mathbb{R}_+$ the discrete event time, $C \in \mathbb{R}_+$ the right-censoring time (i.e, the time after which the outcome is not observed anymore) and $\Delta=\mathds{1}\{T\le C\}$ the corresponding event observation indicator. 
As a result, three situations can arise as illustrated in Figure \ref{fig:censoring}: the event realization is observed (line 1), the event did not occur within the observed horizon (line 2) or the datapoint is censored meaning that the outcome is not observed after the right-censoring time and that the event may (or may not) have occurred (line 3). In this last case, we assume the value taken by the outcome realizations is reported as $\mathrm{NaN}$. 
Even if different survival distributions are used in the literature (e.g. survival curve, hazard ratio and cumulative incidence function (CIF)), in this work, we focus on the conditional CIF for the stake of clarity. However, all the analyses of this work can be directly extended to the other survival distributions. The conditional CIF is defined as the probability that the event realization was observed before a given time horizon conditionally on the covariates and treatment values, i.e., $\mathbb{P}(T\le \zeta \mid \mathbf{X},A)$, and is usually denoted $F(\zeta \mid \mathbf{X},A)$ in the survival analysis literature.
Hence, the time-to-effect treatment heterogeneity can be defined as a collapsible causal contrast \citep{huitfeldt2019collapsibility} between two interventional CIFs \citep{young2020causal} which we denote $\theta_{\text{CIF}}(\zeta,\mathbf{X})$\footnote{Let us note that, as $\mathbb{P}(T\le \zeta) = \mathbb{E}[\mathds{1}\{T\le \zeta\}]$, $\theta_{\text{CIF}}(\zeta,\mathbf{X})$ can be rewritten $\theta_{\text{CIF}}(\zeta,\mathbf{X}) = \mathbb{E}[\mathds{1}\{T\le \zeta\} \mid \mathbf{X}, do(A=1)] - \mathbb{E}[\mathds{1}\{T\le \zeta\} \mid \mathbf{X}, do(A=0)]$ underlying its similarity with a usual HTE expression.}: $\theta_{\text{CIF}}(\zeta,\mathbf{X}) = \mathbb{P}(T\le \zeta \mid \mathbf{X}, do(A=1)) - \mathbb{P}(T\le \zeta \mid \mathbf{X}, do(A=0))$

The goal of this paper is to study the class of survival meta-learners which estimate time-to-effect treatment heterogeneity $\theta_{\text{CIF}}(\zeta,\mathbf{X})$ from a set of independent and identically distributed observations, across $n$ individuals tracked over $m$ time horizons, assumed to be drawn from the SCM $\mathcal{M}$. The observations are denoted $\{\mathbf{x}_i,a_i,y^{\zeta_k}_{i}\}_{i\in[1,n], \, k\in[1,m]}$.

\subsection{Categorizing Survival Meta-Learners}\label{sec:taxonomy}

This section introduces a taxonomy 
categorizing survival meta-learning methods along two dimensions: the class of survival data fitting procedure 
and the class of meta-learner. 

\subsubsection{Survival data fitting procedure}\label{sec:taxonomy_surv}

Survival data fitting procedures estimate the outcome-related nuisance functions of a survival meta-learner, i.e., the conditional CIF $F(\zeta \mid \mathbf{X}, A)$ at the horizons of interest, while accounting for censoring. We distinguish three types of procedures according to how they handle censoring.

\paragraph{Intrinsic survival models.} We refer to intrinsic survival models any model that accommodate right-censoring through survival-specific objectives and model architectures, i.e., an approach that is not model agnostic. Classical examples include the semi-parametric Cox proportional hazards model, which assumes proportional hazards \citep{cox1972regression}, and parametric accelerated failure time (AFT) models, which assume that covariates act multiplicatively on survival time \citep{buckley1979linear, kalbfleisch_statistical_2002}. Nonparametric approaches include, random survival forest (RSF) \citep{ishwaran2008random}, survival boosting \citep{alberge2025survivalboost},
as well as neural architectures such as DeepSurv \citep{katzman2018deepsurv}, Deep Survival Machines \citep{nagpal2021deep}, DeepHit \citep{lee2018deephit}, and transformer-based SurvTRACE \citep{wang2022survtrace}. However, the higher expressivity of nonparametric approaches may entail higher computational costs, greater susceptibility to overfitting, and the need for careful hyperparameter tuning and post-hoc calibration.

\paragraph{Inverse probability of censoring weighting.} IPCW \citep{stute1993consistent,stute1999nonlinear,vock2016adapting} is a model agnostic approach that corrects for censoring bias by weighting observed outcomes at a given time horizon $\zeta$ by the inverse probability of remaining uncensored up to that time as estimated by a censoring model: $g(\zeta\mid\mathbf{x}_i,a_i)
=\mathbb{P}(c_i>\zeta\mid\mathbf{x}_i,a_i)$. The IPC weights $w_i^{\zeta}$ and their associated outcome observation $y_i^{\zeta}$ are defined as follows:
\begin{align}
\forall i \in [1,n], \; (y_i^{\zeta},w_i^{\zeta}) &=
\begin{cases}
\left(1,\frac{1}{\widehat g(t^-_i|\mathbf{x}_i, a_i)}\right),
& \text{if } \delta_i=1,\ t_i\leq \zeta,\\[3pt]
\left(0,\frac{1}{\widehat g(\zeta|\mathbf{x}_i, a_i)}\right),
& \text{if } \min(t_i,c_i) > \zeta,\\[3pt] 
(\mathrm{NaN},0), & \text{otherwise},
\end{cases}
\label{eq:ipcw_labels_weights}
\end{align}

\noindent with $t^-_i$ being the time immediately before the event realization. IPCW builds a supervised model $f_{\zeta}$ to estimate the CIF at each time $\zeta$ through empirical binary cross-entropy (BCE) loss minimization:

\begin{align}
\widehat{F}(\zeta | \mathbf{X}, A) = \arg\min_{f\in\mathcal{F}} \sum_{i=1}^n w_i^{\zeta} \, \ell_{\mathrm{BCE}}\bigl(y_i^{\zeta}, f(\mathbf{x}_i, a_i)\bigr)
\label{eq:ipcw_horizon_loss}
\end{align}

\noindent with $\mathcal{F}$ any class of supervised classifier. Each horizon-specific model $\widehat{F}(\zeta | \mathbf{X}, A)$ is fitted independently precluding information sharing across time which may notably produce non-monotonic CIF curves. The weights $w_i^{\zeta}$ need to be estimated beforehand either by an intrinsic survival model or a set of time-specific supervised models as long as the conditional non-informative censoring and censoring positivity assumptions are respected.

\paragraph{Survival stacking (SS).} SS transforms right-censored survival data into individual--time observations, enabling survival estimation across time-horizons with any binary classifier and without bespoke survival-specific loss functions \citep{craig_survival_2021,craig_review_2025}. While initially developed to model discrete-time hazards from which the CIF is recovered, \citet{kim_tabular_2026} recently demonstrated that directly learning the CIF by minimizing a BCE loss over a stacked datasets with cumulative incidence labels was a more robust and a Fisher-consistent approach. The stacked dataset notably considers time as an input variable and ignores unobserved outcome realizations: $\{\mathbf{x}_i, a_i, \zeta_k, y^{\zeta_k}_i \mid y^{\zeta_k}_i \neq \mathrm{NaN}\}_{i\in[1,n], \, k\in[1,m]}$. As a result, the CIF is estimated as follows: 
\begin{align}
\widehat{F}(\zeta | \mathbf{X}, A) =
\arg\min_{f\in\mathcal F}
\sum_{k=1}^{m}
\sum_{\substack{i=1}}^{n}
\widehat g(\zeta_k\mid\mathbf{x}_i,a_i)
\,w_i^{\zeta_k}\,
\ell_{\mathrm{BCE}}\!\left(
y_i^{\zeta_k},
f(\mathbf{x}_i,a_i,\zeta_k)
\right).
\label{fig:direct_cif_stacking}
\end{align}
Unlike standard IPCW, which attempts to recover the complete-case BCE risk, SS weighting scheme retains the censoring survival probability at each horizon, yielding bounded weights and recovering the population objective of \citet{kim_tabular_2026}. Both objectives are Fisher-consistent under conventional survival identification assumptions, however the proposed weighting is expected to offer numerical stability benefits. For complete theoretical details see Appendix~\ref{app:ss_fisher_consistency}.

\subsubsection{Meta Learning Architecture}\label{sec:taxonomy_meta_learn}

While survival data fitting procedures solve the nuisance estimation tasks involving censoring, meta-learners are used to decompose the estimation of $\theta_{\text{CIF}}(\zeta, \mathbf{X})$ into a set of supervised nuisance estimation tasks. We categorize them according to the graphical criterion they rely on.

\paragraph{Backdoor.} Backdoor meta-learners assume that a set of observed covariates blocks every backdoor path between the treatment and the outcome, i.e., $A \perp\!\!\!\perp Y^{\zeta} \mid \mathbf{X}_{\text{Pre}} $. They assume conditional exchangeability, along with treatment positivity and consistency. 
This class, by far the most studied, has already been categorized by \citet{curth2021nonparametric}. They distinguish one-step plug-in learners, such as the S- and T-learners \citep{kunzel_metalearners_2019}, from two-step learners. The latter regress a pseudo-outcome built through regression adjustment (e.g., X- \citep{kunzel_metalearners_2019}), propensity weighting (e.g., PW- \citep{athey2016recursive}, or a doubly robust strategy (e.g., DR- \citep{kennedy2023towards}). By targeting the treatment effect directly, two-step learners can exploit its structure when it is simpler to estimate than the outcome functions. In addition, their second-stage regression partly corrects the bias of the first-stage estimates.

\paragraph{Frontdoor.} Frontdoor meta-learners handle hidden confounding between treatment and outcome by exploiting an observed mediator $\mathbf{M} \subseteq \mathbf{X}_{\text{Post}}$ that intercepts every directed path from $A$ to $Y^{\zeta}$. 
They rely on the conditional frontdoor criterion \citep{fulcher2020robust} requiring: (i) that the treatment-mediator relation be unconfounded given the pre-treatment covariates (i.e., $A \perp\!\!\!\perp \mathbf{M} \mid \mathbf{X}_{\text{Pre}}$), (ii) that every backdoor path from $\mathbf{M}$ to $Y^{\zeta}$ be blocked by $A$ and the remaining covariates (i.e., $\mathbf{M} \perp\!\!\!\perp Y^{\zeta} \mid A, \mathbf{X}_{\text{Pre}}$), and (iii) treatment and mediator positivity.
The estimate is then obtained combining a propensity model, a mediator model and an outcome model. Frontdoor estimators have mostly targeted average effects \citep{fulcher2020robust, guo2023targeted}. Model-agnostic learners for heterogeneous effects appeared recently with the FD-DR- and FD-R-learners \citep{jung2026debiased}.

\paragraph{Instrumental variable.} IV-based meta-learners rely on the observation of an instrument variable $Z \in \mathbf{X}_{\text{Pre}}$ satisfying three conditions: it must be associated with the treatment (relevance), affect the outcome only through the treatment (exclusion restriction), and be unconfounded given the covariates (independence). These assumptions alone only bound the effect. Point identification therefore requires an additional condition, such as monotonicity of treatment uptake, which identifies the effect among compliers \citep{imbens1994identification}, or the absence of effect modification by the hidden confounders \citep{wang2018bounded}. Existing IV-based meta-learners regress a pseudo-outcome built from nuisance estimates obtained with any machine learning model, such as DR-IV \citep{syrgkanis2019machine} and MRIV \citep{frauen2022estimating}.

\subsection{A Blueprint for Building Survival Meta-Learners}\label{sec:using_taxonomy} 

This section translates the taxonomy (Section \ref{sec:taxonomy}) into a four-step strategy that guides practitioners toward the survival meta-learner selection with regard to their problem of interest.

\paragraph{Step 1: Define the problem.} 
Practitioners should first formulate precisely the survival question they want to answer, since it constrains the choice of survival data fitting procedure in Step 2. This requires two decisions. First, they must verify that the question fits the static treatment setting, i.e., that treatment is assigned at a fixed landmark time and that its effect on the time-to-event outcome is the quantity of interest. Second, they must specify the desired temporal resolution of $\theta_{\text{CIF}}(\zeta, \mathbf{X})$: a low resolution refers to estimation at a limited set of prespecified horizons, whereas a high resolution refers to estimation at numerous prespecified horizons, or at arbitrary horizons requested at inference time.
Once the survival question is defined, practitioners must examine which causal assumptions their data can support, as these determine the class of meta-learner in Step 3. When treatment assignment can be randomized, e.g., through a Randomized Controlled Trial (RCT) or an A/B test \citep{fisher1936design,cochran1948experimental}, we recommend doing so and refer to the resulting data as RCT-like data. By design, randomization directly satisfies the identification assumptions of most meta-learners, namely conditional exchangeability, treatment positivity and a known propensity score, making it the gold standard for causal effect estimation. When experiments are prohibitively expensive, impractical or unethical, practitioners must rely on observational data and list the causal assumptions they can realistically make with respect to the backdoor, frontdoor and IV criteria (Section \ref{sec:taxonomy_meta_learn}). Concretely, this requires: (i) partitioning the covariates into pre-treatment $\mathbf{X}_{\text{Pre}}$ and post-treatment $\mathbf{X}_{\text{Post}}$ variables; (ii) assessing whether $\mathbf{X}_{\text{Pre}}$ blocks every backdoor path between $A$ and $Y^\zeta$; (iii) determining whether a variable of $\mathbf{X}_{\text{Pre}}$ can plausibly act as an instrument $Z$; and (iv) identifying whether a subset $M \subseteq \mathbf{X}_{\text{Post}}$ intercepts every directed path from $A$ to $Y^\zeta$. Importantly, these assumptions are untestable from observed data alone and must be justified by domain knowledge, for instance through a causal graph elicited with domain experts. The assumptions retained here determine the identification strategies available in Step 3 and are formalized in Step 5.

\paragraph{Step 2: Select the survival data fitting procedure.} The choice of survival representation should be guided by the desired temporal resolution, computational budget, and the compatibility of the previous with available predictive model architectures.
When predictions are required at a low temporal resolution, IPCW may offer a favorable trade-off between predictive performance and computational cost allowing simple models (e.g. logistic regression) to focus on individual prediction tasks. Conversely, when high temporal resolution is required, intrinsic survival models and SS may be preferable, as they enable joint learning across time. This flexibility can increase computational costs and model complexity, since a single classifier must capture time-dependent covariate effects. Nevertheless, for practitioners interested in fast testing the integration of novel classifier architectures as nuisance base models, SS provides a flexible and easy-to-use framework to do so.
The three families of survival approaches also entail distinct methodological considerations. Both IPCW and SS require additional estimation of the censoring process. Hence, practitioners must ensure that the latter is compatible with the assumed independence structure. For instance, the marginal Kaplan--Meier model \citep{kaplan1958nonparametric} can only guarantee identification under the stronger condition of marginally non-informative censoring, $T \perp\!\!\!\perp C $. Furthermore, independently fitted horizon-specific IPCW models and SS may produce non-monotonic CIF estimates, potentially requiring post-processing through cumulative maximum correction or isotonic regression. Note that SS tend to produce non-monotonic CIF estimates to a much lesser extent than IPCW.

\paragraph{Step 3: Select the meta-learner.} 
The choice of meta-learner first depends on the type of data available and on the identification criterion it supports. With RCT-like data, IV-based meta-learners cannot be used, since there is no instrumental variable, and frontdoor-based meta-learners lose their appeal, as the treatment is already unconfounded with the outcome. Backdoor-based meta-learners are therefore favored. Building on \cite{curth2021nonparametric}, we mostly recommend doubly robust learners: as the propensity score is known by design, the pseudo-outcome is unbiased however poorly the outcome model is fitted. This also holds for propensity-weighted learners, but doubly robust learners additionally benefit from variance reduction. The T-learner remains a reasonable alternative when the treatment effect is about as complex as the outcome functions, or in large-sample settings.
With observational data, practitioners should first select the meta-learner class according to the identification criterion they consider credible (Step 1). Among backdoor-based meta-learners, \cite{curth2021nonparametric} report that plug-in learners tend to perform better when the treatment effect is about as complex as the outcome functions, and that information-sharing plug-in learners (e.g., the S-learner) are preferable under strong treatment imbalance. Under weak overlap, regression-adjusted learners (e.g., the X-learner) may be preferred to doubly robust and propensity-weighted ones, as inverse propensity terms become unstable. Among frontdoor-based meta-learners, \cite{jung2026debiased} suggests the FD-DR-learner as a default choice, since its estimation error depends only on products of nuisance errors, and the FD-R-learner when overlap is weak. Among IV-based meta-learners, MRIV \citep{frauen2022estimating} is recommended for a binary instrument, as it is multiply robust. Otherwise, DR-IV \citep{syrgkanis2019machine} is an interesting alternative, as it allows parametric final-stage estimators, which can reduce computation time and sample size requirements.
Finally, these recommendations guide model selection rather than prescribe a strict recipe, as several studies on heterogeneous treatment effect estimation showed that no learner is best overall and performance depends on the unobserved data-generating process (DGP) \citep{knaus2021machine,curth2021really,curth2023search,mahajan2024empirical}.

\paragraph{Step 4: Select the nuisance base model(s).} Finally, practitioners must choose the predictive algorithms used to estimate the corresponding outcome and additional nuisance functions. This choice should account for expressivity, effective training sample size and computational cost.
The nuisance models must be sufficiently expressive to consistently approximate the functions required by the metalearning and survival approaches. Generally, this is formalized under the realizability assumption \citep{shalev-shwartz_understanding_2014} that implies enough expressivity in the selected model class for correctly modeling all important nonlinearities given enough data. Hence, Simpler architectures, such as penalized logistic regression or generalized additive models \citep{hastie2009elements} offer computational efficiency and may suffice when outcome functions are relatively simple. However, more complex treatment interactions and time-varying effects may require explicitly specified interaction terms. More expressive alternatives, including tree-based ensembles (random forests \citep{breiman2001random}, boosting \citep{friedman2001greedy}, and Bayesian additive regression trees (BART) \citep{Chipman2010BART}) and neural networks, can accommodate nonlinearities and interactions with fewer structural assumptions, albeit potentially at greater computational and tuning costs. BART is particularly appealing in this setting, as its Bayesian regularization provides a principled mechanism for controlling model complexity and incorporating prior knowledge while learning heterogeneous outcome response functions without extensive tuning.
Importantly, the range of compatible algorithms is constrained by the choice in Step 2. Both IPCW and SS permit the use of general-purpose supervised learning architectures, including out-of-the-box pretrained tabular foundation models \citep{kim_tabular_2026}, although only SS allows to jointly learn the treatment time-varying mechanics. On the contrary, intrinsic survival approaches require algorithms specifically designed or adapted for censored outcomes.
Finally, additional nuisance estimators, including treatment propensity and censoring models, should be selected and validated separately, with particular attention to calibration, overfitting, and the stability of downstream treatment-effect estimates. Censoring models warrant particular attention for time-to-event treatment effect identifiability since the survival consistency of SS and IPCW rests on an accurate estimation of censoring weights (Step 2). 

\paragraph{Step 5: Derive the identification assumptions.} 
The identification assumptions of the resulting survival meta-learner are obtained by collecting those retained in Steps 1 to 4. Some are common to all survival meta-learners built with this blueprint: (i) the static treatment setting; (ii) the stable unit treatment value assumption (SUTVA), i.e., no interference and consistency; (iii) censoring positivity, $\mathbb{P}(C \geq \zeta \mid \mathbf{X}, A) > 0$ at all considered horizons; and (iv) conditional non-informative censoring, $T \perp\!\!\!\perp C \mid (\mathbf{X}, A)$. 
Beyond these, practitioners must add every assumption made by the components selected in Steps 2 to 4, whether causal, 
censoring-related 
or parametric. 
When RCT-like data are used, the assumptions of the selected meta-learner are not relaxed. Instead, conditional exchangeability, treatment positivity and a known propensity score are satisfied by design. Importantly, experimental data come with their own assumptions, which must be verified: proper implementation of the randomization, full compliance (i.e., treatment assignment is equivalent to treatment reception), absence of measurement error, and absence of selection bias. Taken together, and after removing duplicates and hypotheses superseded by stronger ones, 
these assumptions define the setting under which the time-to-event treatment effect $\theta_{\text{CIF}}(\zeta, \mathbf{X})$ is identifiable.

\section{Experiments}\label{sec:experiments} 

This section empirically illustrates some of the recommendations derived from the taxonomy (Section \ref{sec:surv_meta_learning}). To do so, we simulate survival data with right-censored outcomes and static treatments under different causal structures and train several survival meta-learners for time-to-event causal effect estimation built according to our blueprint (Section \ref{sec:using_taxonomy}).
As the taxonomy allows a large space of possible combinations, we warn readers that our simulations do not constitute a comprehensive benchmarking. 
Instead, we aim to illustrate how practitioners can test their own modeling hypotheses and make appropriate choices to build a survival meta-learner for their specific needs.

\subsection{Design}\label{sec:exp_desing}

We consider four causal structures defined over binary variables: hidden confounding, mediation, and a post-treatment collider with either a weak or a strong treatment effect.Each causal structure has a specific causal backbone and a varying subgraph defined over the covariates. The subgraph is randomly sampled to generate five DGPs per causal structure. Then, the time-to-event effect is modeled through time-decaying main effects and multiplicative treatment-covariates interactions for treatment heterogeneity.

To sample binary data from each DGP, we define a Causal Graphical Model (CGM) \citep{peters_17}, i.e., a probabilistic graphical model following the given acyclic causal structure, as an oracle data generator that models causal transition probabilities through a random conditional probability table (CPT). 
For each DGP, we draw 25 i.i.d. training-sample replications of 400 individuals each and and a hold-out test set of 400 individuals. Outcome data is generated at 6 logarithmically equidistant time horizons $\zeta \in [0, 180]$.  CGMs allow sampling of both observational and interventional data. Interventional data is achieved though an "oracle" route where the CGM uses the true CPT as in experimental randomization, and an "empirical" route in which randomization is modeled by fitting the CPT from the training observational sample. We use the "empirical" route to represent poor-quality RCT-like data where no RCT assumption is violated but noise contamination is significant.

We focus on one-step plug-in meat-learners because we do not estimate that the treatment effect is simpler to estimate than the outcome functions. More precisely, we consider S- and T-learners to compare information-sharing (S-) vs non-sharing (T-) learners. The outcome nuisance models are trained with all or half of the training dataset.
Causal effect estimation is assessed through the normalized integrated absolute error 
\( \mathrm{nIAE}_{\mathrm{CIF}}(\zeta, \mathbf{X})
= \int_0^\zeta
|\widehat{\theta}_{\mathrm{CIF}}(s, \mathbf{X})
- \theta_{\mathrm{CIF}}(s, \mathbf{X})|\,ds \times \zeta ^ {-1}
\),  and the time horizon-specific signed bias error \(\mathrm{Bias}_{\mathrm{CIF}}(\zeta,\mathbf{X})=\widehat{\theta}_{\mathrm{CIF}}(\zeta,\mathbf{X}) - \theta_{\mathrm{CIF}}(\zeta,\mathbf{X})\). 

A first experiment investigates the effect of the survival representation and outcome nuisance model under oracle interventional data. S- and T- meta-learners are built using SS or IPCW with BART, random-forest binary classifier, ridge-penalized logistic regression, and RSF.
A second experiment evaluates the impact of the type of input data. We evaluate meta-learner performance under S- and T-architectures, SS with probit BART, and train them with either observational, interventional empirical, or oracle interventional data. 
Our complete benchmarking yielded 14 distinct survival meta-learner configurations and $9,000$ data fits.

More implementation details are available in Appendix \ref{app:implementation_details}.

\subsection{Results}\label{sec:exp_results}
Overall, our results highlight that picking the best survival meta-learner configuration is context dependent as explained in Section \ref{sec:surv_meta_learning}. Similar results were found by extensive benchmarking work not only focused on survival meta-learners \citep{noroozizadeh2026survhte}.

\begin{figure}[t]
    \centering
    \includegraphics[width=0.85\linewidth]{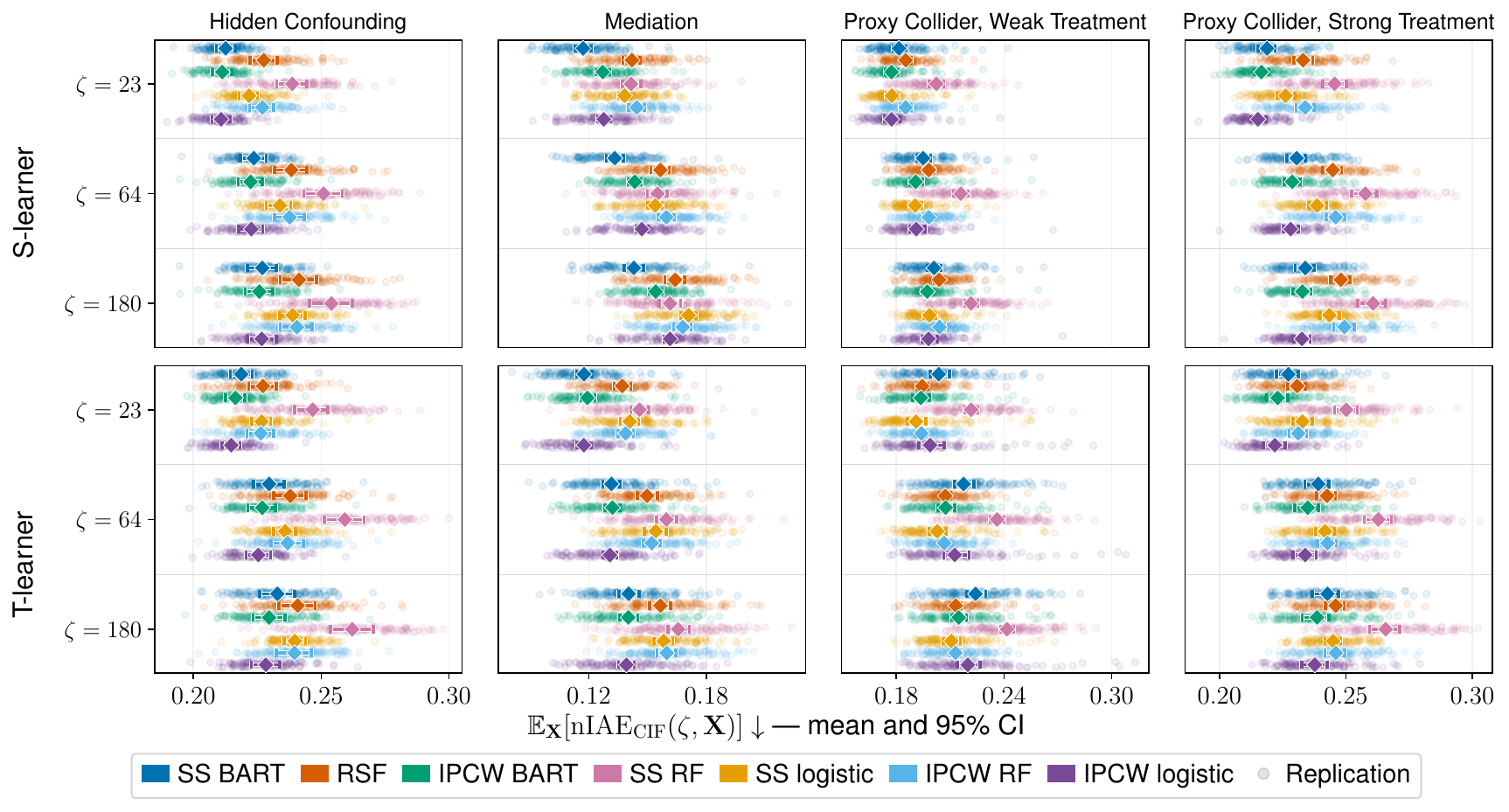}
    \caption{Comparison of the survival data fitting procedure, metalearning strategy, and outcome base model. Causal error is measured as the normalized integrated absolute error on $\widehat \theta_{\text{CIF}}(\zeta, \mathbf{X})$ at the $10$, $50$ and $90$-th quantile time horizons. Lower values are better. Each replication displays the average test set causal error, $\mathbb E_{\mathbf{X}}[\mathrm{nIAE}_{\mathrm{CIF}}(\zeta, \mathbf{X})]$. Diamonds show hierarchical means and uncertainty bars show $95\%$ hierarchical bootstrap confidence intervals, both over replications and DGPs.}
    \label{fig:survival_benchmarkin_nIAE}
\end{figure}

The first experiment shows that, in terms of causal error estimation (Figure \ref{fig:survival_benchmarkin_nIAE}), BART-based SS and IPCW survival meta-learners tend to perform slightly better for both S- and T-learners and across causal settings. Notably, IPCW ridge-penalized logistic regression is highly competitive with nonparametric outcome nuisance models. Although counterintuitive, such behavior might be explained by the single-objective optimization that IPCW provides, which jointly acted with the greater data efficiency and robustness to finite-sample overfitting of regression models. RF-based survival meta-learners performed worse overall, which may indicate the need to improve hyperparameter tuning.

\begin{figure}[t]
    \centering
    \includegraphics[width=0.85\linewidth]{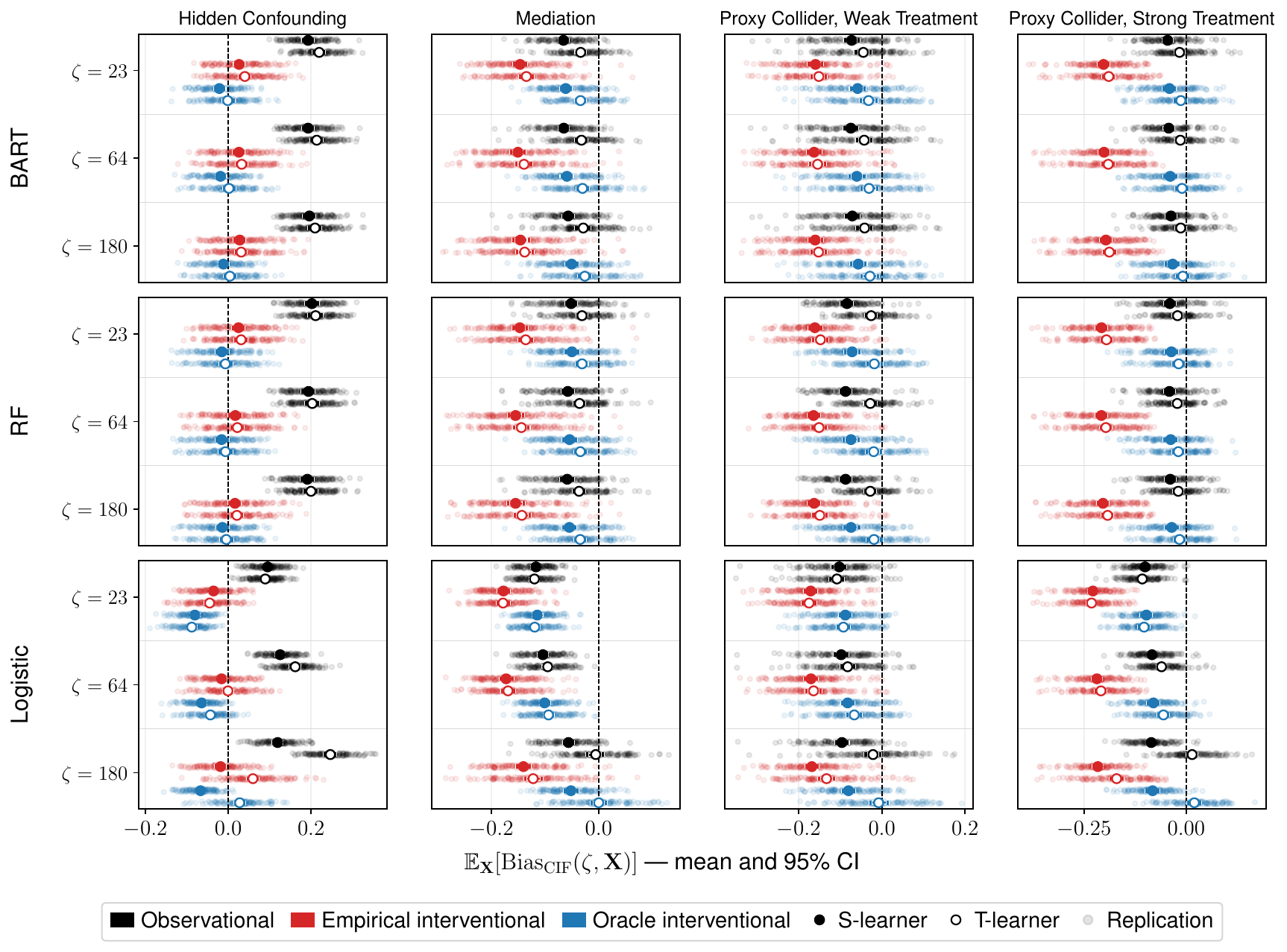}
    \caption{Comparison of training data type across S-and T-learners implemented using SS and BART as outcome response model(s). Causal error is shown as signed bias error on $\widehat \theta_{\text{CIF}}(\zeta, \mathbf{X})$ at the $10$, $50$ and $90$-th quantile time horizons. Values closer to zero are better. Each replication displays test set average causal error, $\mathbb E_{\mathbf{X}}[\mathrm{Bias}_{\mathrm{CIF}}(\zeta, \mathbf{X})]$. Diamonds show hierarchical means and uncertainty bars show $95\%$ hierarchical bootstrap confidence intervals, both over replications and DGPs.}
    \label{fig:randomization_effect}
\end{figure}

The second experiment, showed two main results (Figure \ref{fig:randomization_effect}).
First, RCT-like data allows both meta-learner strategies to better identify the causal effect where the adjustment set does not satisfy the backdoor criterion with observational data. However, in some scenarios, "poor-quality" RCT-like data was detrimental which highlights the value of well designed and ran experiments. 
Secondly, T-learners appear to perform generally better than S-learners, despite S-learners enjoying a larger sample size per outcome base model. A larger training data size may also explain why S-learners tend to show less predictive error (see Table \ref{tab:performance-randomization} in Appendix \ref{app:additional_results}). This result highlights the possible misalignment between predictive and causal optimization.

In light of these results our recommendation to practitioner is to: (i) follow our four-step blueprint to select a set of appropriate survival approaches, meta-learners and nuisance models, (ii) build simulated causal scenarios that resemble the real-world data generating process in which survival meta-learners will be used, and (iii) perform an informative benchmarking study including commonly-used and well-understood baselines such as linear models. 
Then, according to the results of the benchmark, practitioners should identify a reasonable set of survival meta-learner that, a priori, would be expected to perform well in real-world scenarios.

Finally, as a general recommendations, our empirical results suggest two things. First, good quality observational data combined with well selected meta-learner architecture, survival data-fitting, and nuisance models 
can produce better causal effect estimation than with "poor-quality" RCT-like data. 
Second, SS is at least non-inferior to both IPCW and RSF as survival-intrinsic representative while enjoying unique benefits to efficiently evaluate novel meta-learner configurations (see \ref{sec:taxonomy_surv}). Hence, we recommend SS as default choice for practitioners specially when seeking to assess state-of-the-art supervised model architectures as nuisance base model(s).

\section{Limitations and Future Work Directions}\label{sec:limitations_future_work}

Our simulated experiments illustrate the modular construction of survival meta-learners from interchangeable components, showing practitioners how to evaluate novel models built with our taxonomy and blueprint. They are not an exhaustive benchmark. We selected S- and T-learners for their simplicity and practical relevance, particularly in industry settings where these architectures are more easily adopted. Future work should extend the analysis to more complex two-step architectures, namely X-, R-, M-, U-, and DR-learners. Recently published classifier architectures may also be evaluated. For instance, extending the work of \citet{kim_tabular_2026} to causal evaluation is notably promising, given the advantages of tabular foundation models (e.g. zero-shot posterior prediction), their rapid improvement across releases, and their popularity. 

Our framework focuses on point estimation of time-to-event causal effects and disregards uncertainty quantification, which is paramount in high-stakes domains such as medicine. Bayesian and conformal prediction methods adapted to the nuisance models of meta-learners could support uncertainty quantification. Notably, an important extension would be Bayesian modeling of the entire CIF, with coherent posterior distributions for curves and treatment contrasts across horizons. Beyond uncertainty around point estimates, sensitivity analyses and partial-identification results could provide effect bounds when the identifying assumptions are weakened.

We also restrict attention to static treatments, baseline covariates, and a single cause of interest for the outcome. Dynamic extensions would need to accommodate treatment histories, evolving covariates, and changes in their causal roles, including time-varying confounding and collider structures \citep{vanhouwelingen2011dynamic}. Similarly, competing risks, where an event may result from more than one cause, is a common source of violations of the non-informative censoring assumption \citep{tsiatis1975nonidentifiability}. Handling them remains an open research area in survival prediction.

Finally, another interesting research direction would be to extend our taxonomy and blueprint to non-meta-learning survival estimators of treatment effects on time-to-event outcomes such as direct survival causal methods\citep{cui2023estimating}, targeted maximum likelihood estimators \citep{cai2020one, sun2026estimating}, and outcome imputation methods \citep{MeirImputedTrees2025}. \citet{noroozizadeh2026survhte} already provides a broad empirical benchmark. However,a structured taxonomy and a blueprint have yet to be developed. 



\newpage
\bibliography{references}

\appendix



\newpage
\section{Fisher consistency of censoring-weighted survival stacking}
\label{app:ss_fisher_consistency}

We restate Theorem~4.2 of \citet{kim_tabular_2026} under our problem formulation and notation. We slightly adapt the authors' proof to show that the proposed SS weighting scheme, applied to the empirical loss using only observed data, recovers the censoring-weighted population BCE objective, which is Fisher-consistent for the true conditional CIF. This theoretical result relies on the survival assumptions of censoring positivity, $g(\zeta_k\mid\mathbf{x},a)>0$, and conditional non-informative censoring, $T\perp C\mid(\mathbf{X},A)$ for all considered horizons and covariate--treatment values. Note that the censoring model may be simplified to $g(\zeta)$ if the non-informative censoring can be strengthened to unconditional non-informative censoring, $T\perp C$. Following the main text convention we assign event--censoring ties to observed events. 

\paragraph{Fisher consistency of the population objective.}
Following Theorem~4.2 of \citet{kim_tabular_2026}, consider the population loss
\begin{align}
\mathcal{L}_{\mathrm{SS}}(f)
=
\mathbb{E}\left[
\sum_{k=1}^{m}
\mathds{1}\{C>\zeta_k\}
\ell_{\mathrm{BCE}}\left(
\mathds{1}\{T\leq\zeta_k\},
f(\mathbf{X},A,\zeta_k)
\right)
\right].
\label{eq:ss_population_loss}
\end{align}

By the non-informative censoring assumption, 
\[
\mathcal{L}_{\mathrm{SS}}(f)
=
\sum_{k=1}^{m}
\mathbb{E}_{\mathbf{X},A}\Big[
g(\zeta_k\mid\mathbf{X},A)
\mathbb{E}\big[
\ell_{\mathrm{BCE}}\left(
\mathds{1}\{T\leq\zeta_k\},
f(\mathbf{X},A,\zeta_k)
\right)
\mid\mathbf{X},A
\big]
\Big].
\]

For fixed $(\mathbf{x},a,\zeta_k)$, let
$q=F(\zeta_k\mid\mathbf{x},a)$ and
$p=f(\mathbf{x},a,\zeta_k)$.
The conditional expected BCE is
\[
-q\log p-(1-q)\log(1-p).
\]
Since BCE is strictly proper, its unique minimizer
over $p\in[0,1]$ is $p=q$.
Moreover, $g(\zeta_k\mid\mathbf{x},a)>0$ and it is independent of $p$ by the . Thus,
\[
f^*(\mathbf{x},a,\zeta_k)
=
F(\zeta_k\mid\mathbf{x},a)
=
\mathbb{P}(T\leq\zeta_k
\mid\mathbf{X}=\mathbf{x},A=a).
\]
Thus, the population objective is Fisher-consistent
for the true conditional CIF at the considered horizons.

\paragraph{Equivalence with the observable weighted loss.}
The indicator $\mathds{1}\{C>\zeta_k\}$ in
equation~\eqref{eq:ss_population_loss} is not always observable after an event. We therefore construct
the SS loss using the observed labels and the rescaled IPCW weights \(
g(\zeta_k\mid\mathbf{x}_i,a_i)
w_i^{\zeta_k},
\) where $w_i^{\zeta_k}$ are the IPCW weights defined in equation ~\eqref{eq:ipcw_labels_weights}, evaluated here using the true censoring survival function and which omitts stacked datapoints with unobserved labels.

For a fixed horizon $\zeta$, the expected positive-label contribution, conditional on
$\mathbf{X}=\mathbf{x}$ and $A=a$, is 
\begin{align*}
&\mathbb{E}\Bigg[
\frac{
\Delta\mathds{1}\{T\leq\zeta\}
g(\zeta\mid\mathbf{x},a)
}{
g(T^-\mid\mathbf{x},a)
}
\ell_{\mathrm{BCE}}\left(
1,f(\mathbf{x},a,\zeta)
\right)
\Bigm|\mathbf{X}=\mathbf{x},A=a
\Bigg]
\nonumber\\
&\quad =
g(\zeta\mid\mathbf{x},a)
\int_0^\zeta
\frac{
\mathbb{P}(C\geq s\mid
\mathbf{X}=\mathbf{x},A=a)
}{
g(s^-\mid\mathbf{x},a)
}
\,dF(s\mid\mathbf{x},a)
\,
\ell_{\mathrm{BCE}}\left(
1,f(\mathbf{x},a,\zeta)
\right)
\nonumber\\
&\quad =
g(\zeta\mid\mathbf{x},a)
F(\zeta\mid\mathbf{x},a)
\ell_{\mathrm{BCE}}\left(
1,f(\mathbf{x},a,\zeta)
\right).
\end{align*}
The final equality follows from conditional independent censoring and $g(s^-\mid\mathbf{x},a) =\mathbb{P}(C\geq s\mid \mathbf{X}=\mathbf{x},A=a)$.

Similarly, the expected negative-label contribution is 
\begin{align*}
&\mathbb{E}\Big[
\mathds{1}\{T>\zeta,C>\zeta\}
\ell_{\mathrm{BCE}}\left(
0,f(\mathbf{x},a,\zeta)
\right)
\mid\mathbf{X}=\mathbf{x},A=a
\Big]
\nonumber\\
&\quad =
g(\zeta\mid\mathbf{x},a)
[1-F(\zeta\mid\mathbf{x},a)]
\ell_{\mathrm{BCE}}\left(
0,f(\mathbf{x},a,\zeta)
\right).
\end{align*}

which warrants the censoring-adjusted weight scheme that decomposes as
\begin{align}
g(\zeta_k\mid\mathbf{x}_i,a_i)w_i^{\zeta_k}
=
\begin{cases}
\dfrac{g(\zeta_k\mid\mathbf{x}_i,a_i)}
      {g(t_i^-\mid\mathbf{x}_i,a_i)},
& \delta_i=1,\ t_i\leq\zeta_k,\\[8pt]
1,
& \min(t_i,c_i)>\zeta_k,\\[3pt]
0,
& \text{otherwise}.
\end{cases}
\label{eq:ss_adjusted_weights}
\end{align}

Unlike standard IPCW, the proposed weighting scheme only adjusts positive-label observations, considerably reducing the amount of weighted instances. Moreover, the adjusted weights are bounded by one, potentially improving numerical stability by avoiding large inverse-probability weights and reducing the influence of heavily censored horizons.

Combining both weighting contributions yields
\begin{align*}
&\mathbb{E}\Big[
g(\zeta_k\mid\mathbf{X},A)
w^{\zeta_k}
\ell_{\mathrm{BCE}}\left(
y^{\zeta_k},
f(\mathbf{X},A,\zeta_k)
\right)
\mid\mathbf{X}=\mathbf{x},A=a
\Big]\\
&\quad =
g(\zeta_k\mid\mathbf{x},a)
\mathbb{E}\Big[
\ell_{\mathrm{BCE}}\left(
\mathds{1}\{T\leq\zeta_k\},
f(\mathbf{x},a,\zeta_k)
\right)
\mid\mathbf{X}=\mathbf{x},A=a
\Big].
\end{align*}

where the left-hand expectation includes only observed-label contributions and $g(\zeta_k\mid\mathbf{x}_i,a_i) w_i^{\zeta_k}$ denotes the population counterpart of the individual weights.

In essence, the weighting correction we introduce is necessary because, following an observed event, the latent censoring time is unknown, even though the cumulative event label remains observable at all subsequent horizons. Under conditional independent censoring, the ratio
$g(\zeta_k\mid\mathbf{x}_i,a_i)/
g(t_i^-\mid\mathbf{x}_i,a_i)$ adjusts these positive-label contributions to recover the censoring-weighted population objective.

Summing over horizons and taking expectations over $(\mathbf{X},A)$ recovers equation~\eqref{eq:ss_population_loss}. Hence, the observable censoring-weighted SS loss
has the same unrestricted population minimizer:
\begin{align*}
f^*(\mathbf{x},a,\zeta_k)
=
F(\zeta_k\mid\mathbf{x},a).
\end{align*}

This result establishes Fisher consistency for the population objective provided the true censoring function.

\newpage 
\section{Experimental Details and Implementation}
\label{app:supp_experimental}

\subsection{Simulation implementation details}
\label{app:implementation_details}
\subsubsection{Causal scenarios}\label{app:implementation_details_causal_scenarios}
We consider four causal structures: hidden confounding, mediation, and a post-treatment collider with either a weak or a strong treatment effect (see Figure~\ref{fig:causal_scenarios}). 
DAGs for a scenario share a fixed causal backbone but differ in a randomly generated baseline-covariate subgraph defined over $\mathbf{X_{bs}}$. To generate it, each admissible forward edge is assigned probability $0.2$ and sampled at random. We use this procedure to sample five distinct DGPs per causal scenario. 

\tikzset{
    causal/.style={
        ->,
        >={Latex[length=2mm,width=1.4mm]},
        line width=0.7pt
    },
    nodebase/.style={
        circle,
        draw,
        line width=0.7pt,
        minimum size=7mm,
        inner sep=1pt,
        font=\small
    },
    treat/.style={
        nodebase,
        fill=blue!10
    },
    latent/.style={
        nodebase,
        dashed
    },
    outcome/.style={
        nodebase,
        fill=ForestGreen!13
    }
}

\begin{figure}[h!]
\centering

\begin{subfigure}[t]{0.32\columnwidth}
\centering

\begin{tikzpicture}

    \node[latent]   (U) at (-1.1,1.5) {$U$};

    \node[treat]    (A)  at (0,0.5)    {$A$};
    \node[nodebase] (X)  at (1.0,0.5) {$\mathbf{X_{bs}}$};

    \node[outcome]  (Y)  at (0,-1.0)   {$Y_{\zeta}$};

    \draw[causal] (U) -- (A);

    \draw[causal] (X) to[bend left=18] (Y.east);

    \draw[causal] (U) to[bend right=18] (Y);

    \draw[causal] (A) -- (Y);

\end{tikzpicture}

\caption{Hidden confounding}
\label{fig:confounding}
\end{subfigure}
\hfill
\begin{subfigure}[t]{0.32\columnwidth}
\centering

\begin{tikzpicture}

    \node[treat]    (A) at (-0.5,1.5)  {$A$};
    \node[nodebase] (M) at (-0.5,0.25) {$M$};
    \node[nodebase] (X) at (0.5,0.25)  {$\mathbf{X_{bs}}$};
    \node[outcome]  (Y) at (0,-1.25)   {$Y_{\zeta}$};

    \draw[causal] (A) -- (M);
    \draw[causal] (X) -- (Y);
    \draw[causal] (M) -- (Y);
    \draw[causal] (A.south west) to[bend right=45] (Y.west);

\end{tikzpicture}

\caption{Mediation}
\label{fig:mediation}
\end{subfigure}
\hfill
\begin{subfigure}[t]{0.32\columnwidth}
\centering

\begin{tikzpicture}

    \node[latent]   (U) at (0,1.75)      {$U$};
    \node[nodebase] (P) at (-1.0,0.75)   {$P$};
    \node[nodebase] (X) at (1.0,0.0)    {$\mathbf{X_{bs}}$};
    \node[treat]    (A) at (-1.75,-1.00) {$A$};
    \node[outcome]  (Y) at (0,-1.5)      {$Y_{\zeta}$};

    \draw[causal] (U) -- (P);
    \draw[causal] (A) -- (P.south west);

    \draw[causal] (U) -- (Y);
    \draw[causal] (X) -- (Y);

    \draw[
        <->,
        line width=0.7pt,
        dashed,
        red!60
    ]
    (P.south) to[bend right=10] (Y.north west);

    \draw[causal] (A) -- (Y.west);

\end{tikzpicture}

\caption{Confounded informative post-treatment collider (informative treatment proxy)}
\label{fig:proxy}
\end{subfigure}

\caption{
Causal structures for each simulated DGP. Prognosis for outcome $Y\in \{0,1\}$ is simulated as an absorbing node $Y_\zeta$ evaluated at each time horizon according to our definition of outcome labels as defining cumulative incidence.}
\label{fig:causal_scenarios}

\end{figure}
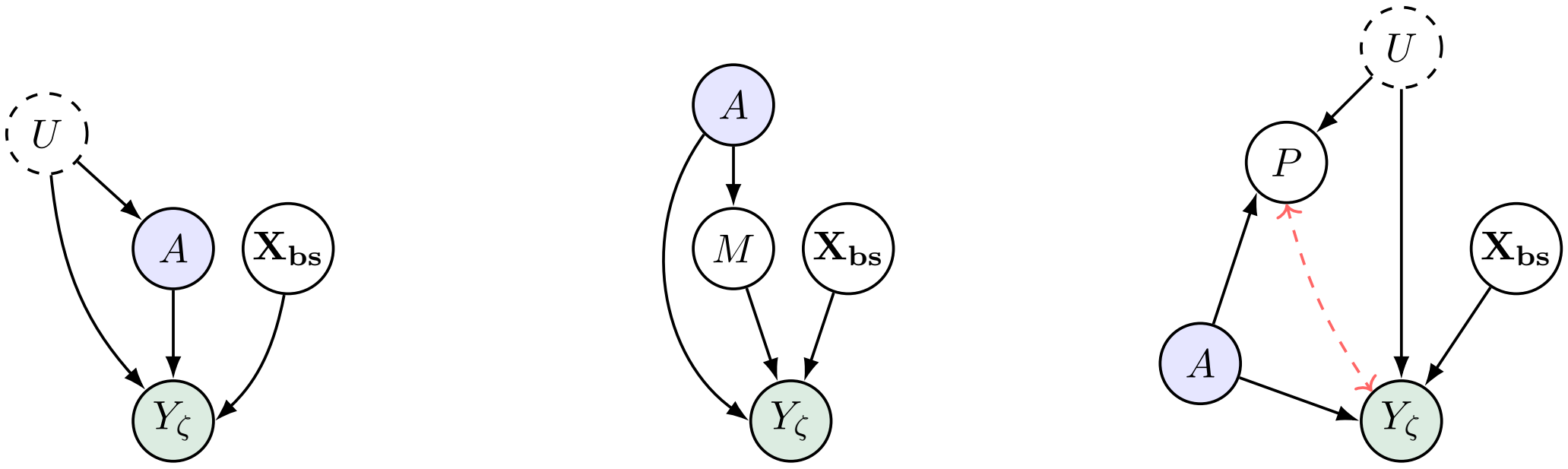
\subsubsection{Data generation.}
Experimental data is generated under no selection bias, faithful treatment assignment, and no measurement bias for causal identification. Binary baseline covariates, treatment, and scenario-specific variables randomly sampled according to the transition probabilities formalizesd in the CPT of each DGP PGM. To generate outcome data, we define the conditional event hazard at each horizon $\zeta_k\in\{\zeta_1,\ldots,\zeta_m\}$ from which cumulative incidence probabilities are generated:
\begin{align}
h_k(\mathbf{x},a)
&=
\operatorname{clip}_{[0.02,\,0.98]}
\left\{\operatorname{expit}\left[
-7.5 + 0.08(k-1)
+ \sum_{v\in\operatorname{pa}(Y)} \beta_{v,k}v
+ \sum_{(j,\ell)\in\mathcal P} x_jx_\ell
+ \gamma_k a\sum_j x_j
\right]\right\}, \\
F(\zeta_k\mid\mathbf{x},a)
&= 1-\prod_{r=1}^{k}\{1-h_r(\mathbf{x},a)\},
\end{align}
where $\mathcal P=\{(0,1),(2,3)\}$ and the treatment--baseline interaction
coefficient increases across horizon indices as $\gamma_k=0.5+0.5(k-1)/(m-1)$. For each outcome main effect, we independently sample a final retention $R_v\sim\operatorname{Beta}(2,6)$ per DGP and set
\[
\beta_{v,k}
=
\beta_{v,1}
R_v^{(\zeta_k-\zeta_1)/(\zeta_m-\zeta_1)}.
\]
Thus, outcome main-effect coefficients decay exponentially in elapsed time and retain, on average, 25\% of their initial value at the last horizon. The treatment--baseline interactions follow their separate schedule above. We use six approximately logarithmically spaced horizons between 1 and 180. Absorbing cumulative-event labels are generated from the resulting survival distribution to generate the outcome binary labels $Y_\zeta$  used to train meta-learners.

Table~\ref{tab:simdesign} summarizes the scenario-specific coefficients. The hidden-confounder scenario includes $U\to A$ and $U\to Y_\zeta$. The mediated scenario includes $A\to M\to Y_\zeta$ and, through the treatment--baseline interactions, a direct treatment-to-outcome path. In the proxy scenarios, $A$ and the hidden variable $U$ both cause the
post-treatment proxy $P$, while both also affect the outcome.

\begin{table}[t]\centering\small
\caption{Simulated data generation processes; coefficient values are log-odds.}\label{tab:simdesign}
\begin{tabular}{p{.21\linewidth}p{.1\linewidth}p{.45\linewidth}l}\hline
Setting & Structure & Landmark main effects coefficients, $\beta_0$    & Conditioning set\\\hline
Hidden confounding & Fig.\ref{fig:confounding} & $U\rightarrow A$: 3;  $U\rightarrow Y_\zeta $: 3.0 &$A, \mathbf{X_{bs}}$ \\
Mediation & Fig.\ref{fig:mediation} & $A\to M$: 2; $M\to Y$: 1  & $A, M, \mathbf{X_{bs}}$\\
Proxy collider, weak treatment &Fig.\ref{fig:proxy} &  $A\rightarrow Y_\zeta$: .5;  $U\rightarrow Y_\zeta $: 3.5; $U\rightarrow P$: .5 $A\rightarrow P$: 5  & $A, P, \mathbf{X_{bs}}$\\
Proxy collider, strong treatment & Fig.\ref{fig:proxy} & $A\rightarrow Y_\zeta$: 1.5;  $U\rightarrow Y_\zeta $: 3; $U\rightarrow P$: .5 $A\rightarrow P$: 3 & $A, P, \mathbf{X_{bs}}$ \\\hline
\end{tabular}
\end{table}

We simulate independent right censoring with a nominal dropout probability of $0.33$ and uniformly sample the last observed horizon among the available dropout horizons. Event occurrence takes precedence over censoring at a shared horizon. Subjects observed event-free through the last horizon are administratively censored after that horizon. Censoring survival is estimated using the Kaplan--Meier estimator and we assume unconditional non-informative censoring.

\subsubsection{Estimation}
\label{app:estimation_details}

IPCW meta-learners were implemented with a isotonic regression correction fallback that was fired only when predicted CIFs violated monotonicity. SS and RSF predictions were not isotonic-corrected. BART, RF, and logistic-regression models were fitted using default hyperparameters everywhere.

\subsubsection{Evaluation metrics}
\label{app:eval_metrics}

In addition to the conditional CIF contrast, we consider the conditional restricted mean time
lost (RMTL) contrast, a complementary causal estimand expressed in
units of time:
\[
\theta_{\mathrm{RMTL}}(\zeta,\mathbf{X})
=
\int_0^\zeta \theta_{\mathrm{CIF}}(s,\mathbf{X})\,ds
\]
\citep{andersen2013decomposition,zhao2018estimating}. This contrast
accumulates the treatment effect over follow-up. Its negative,
$-\theta_{\mathrm{RMTL}}(\zeta,\mathbf{X})$, represents the conditional
expected gain in event-free time due to treatment and is equivalent
to the corresponding difference in restricted mean survival time
\citep{voinot2025treatment,voinotCausalSurv2025}.

For a covariate profile $\mathbf{X}$, the horizon-specific absolute conditional error on the CIF contrast is defined as
\[
\mathrm{AE}_{\mathrm{CIF}}(\zeta,\mathbf{X})
=
\left|
\widehat{\theta}_{\mathrm{CIF}}(\zeta,\mathbf{X})
-
\theta_{\mathrm{CIF}}(\zeta,\mathbf{X})
\right|,\]
similarly the signed bias error  
\[
\mathrm{Bias}_{\mathrm{CIF}}(\zeta,\mathbf{X})
=
\widehat{\theta}_{\mathrm{CIF}}(\zeta,\mathbf{X})
-
\theta_{\mathrm{CIF}}(\zeta,\mathbf{X})
\]
which allows to spot any systematic overestimation or underestimation of the treatment effect.
To summarize accuracy over follow-up the conditional integrated absolute error measures
\[
\mathrm{IAE}_{\mathrm{CIF}}(\zeta,\mathbf{X})
=
\int_0^\zeta
\left|
\widehat{\theta}_{\mathrm{CIF}}(s,\mathbf{X})
-
\theta_{\mathrm{CIF}}(s,\mathbf{X})
\right|\,ds.
\]
which we normalize by the timespan to allow fair comparison across different time horizons $\zeta$,
\[
\mathrm{nIAE}_{\mathrm{CIF}}(\zeta,\mathbf{X})
=\frac{\mathrm{IAE}_{\mathrm{CIF}}(\zeta,\mathbf{X})}{\zeta}
\]
We also evaluate the absolute error of the more interpretable RMTL contrast. For the conditional effect, this is defined as
\[
\mathrm{AE}_{\mathrm{RMTL}}(\zeta,\mathbf{X})
=
\left|
\widehat{\theta}_{\mathrm{RMTL}}(\zeta,\mathbf{X})
-
\theta_{\mathrm{RMTL}}(\zeta,\mathbf{X})
\right|,
\]
which is expressed in units of time. Importantly, causal effect errors on $\theta_{\mathrm{RMTL}}(\zeta,\mathbf{X})$ at different times may cancel accruing  small error before the absolute value is taken. This property may hide inaccuracies in CIF causal effect estimates at individual horizons. Also, note that by the triangle inequality, $\mathrm{nIAE}(\zeta)$ bounds the corresponding RMTL error:
\[
\mathrm{AE}_{\mathrm{RMTL,CATE}}(\zeta,\mathbf{X})
\leq
\mathrm{IAE}_{\mathrm{CATE}}(\zeta,\mathbf{X}).
\]
Thus, controlling IAE also controls an upper bound on RMTL contrast error; this property can be useful when defining a minimax loss for both survival causal effects estimands. 

As complementary predictive metrics, we report IPCW-adjusted Brier scores, time-dependent AUC, and the IPCW-adjusted concordance index for the meta-learners we train on the test set. 

\newpage
\subsection{Additional Results}\label{app:additional_results}

\begin{figure}[h]
    \centering
    \includegraphics[width=1\linewidth]{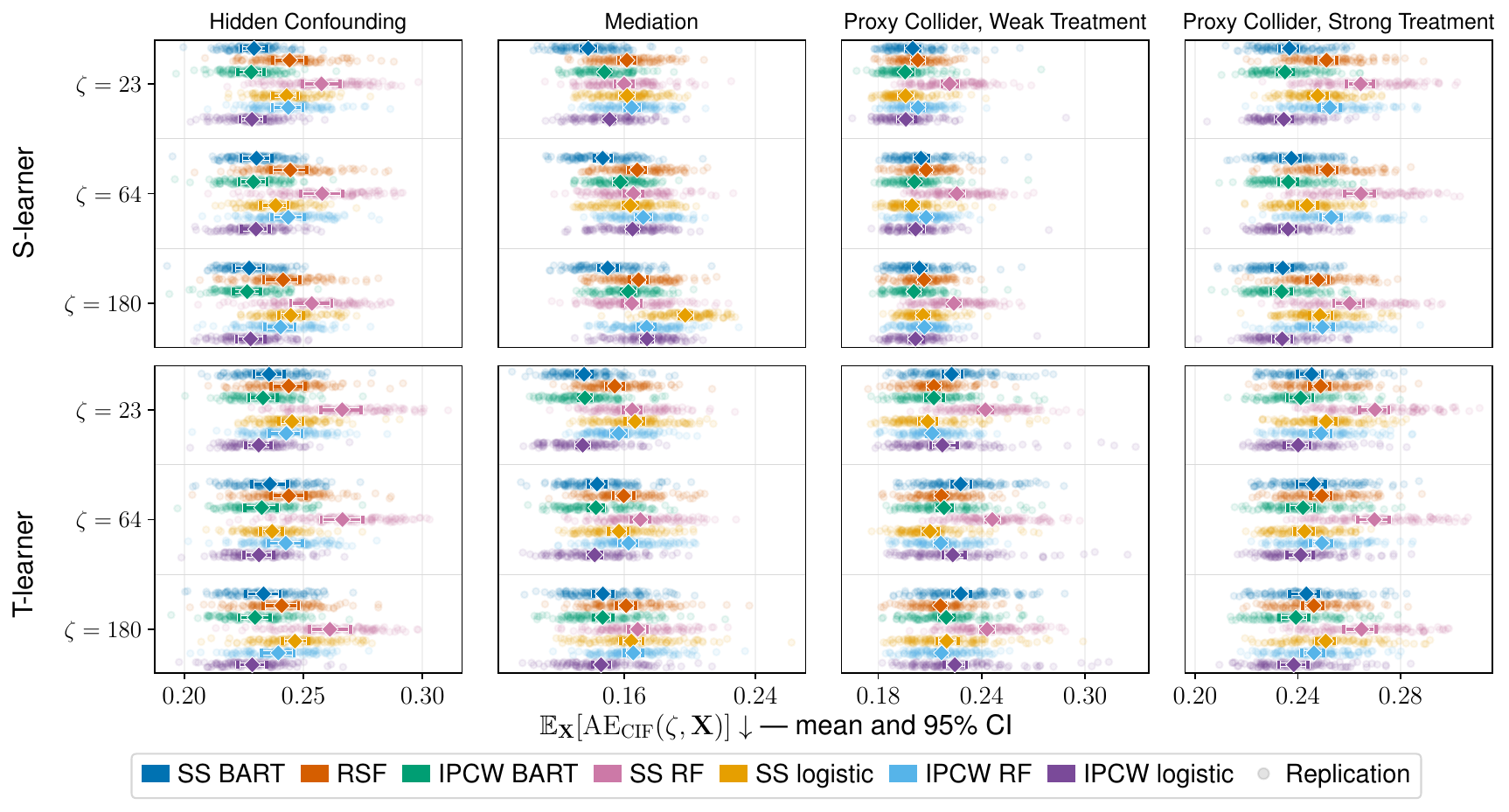}
    \caption{Comparison of the survival data fitting procedure, metalearning strategy, and outcome base model. Causal error is measure via the normalized integrated absolute error on the CIF at the $10$, $50$ and $90$-th quantile time horizons. Each replication displays the average test set causal error, $\mathbb E_{\mathbf{X}}[\mathrm{AE}_{\mathrm{CIF}}(\zeta, \mathbf{X})]$. Diamonds show hierarchical averages of test average causal error over replications within each DGP and then across DGPs for each causal scenario. Uncertainty is estimated via $95\%$ hierarchical bootstrap confidence intervals.}
\end{figure}

\begin{figure}[h]
    \centering
    \includegraphics[width=1\linewidth]{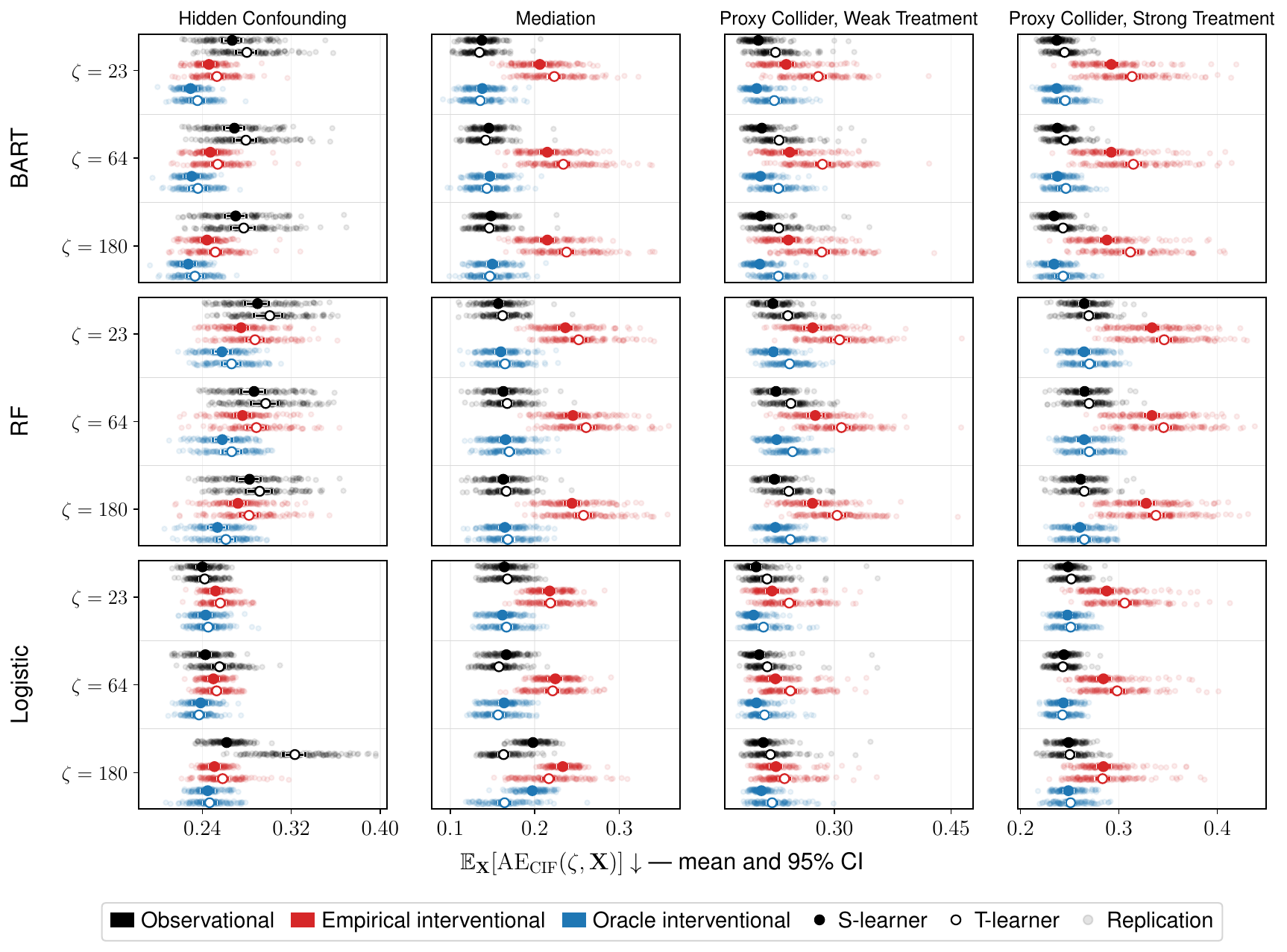}
    \caption{Comparison of treatment randomization paradigms for generate training data across S-and T-learners implemented using SS and BART as outcome response model(s). Causal error is shown as signed bias error at the $10$, $50$ and $90$-th quantile time horizons. Each replication displays test set average causal error, $\mathbb E_{\mathbf{X}}[\mathrm{AE}_{\mathrm{CIF}}(\zeta, \mathbf{X})]$. Diamonds show hierarchical averages of test average causal error over replications within each DGP and then across DGPs for each causal scenario. Uncertainty is estimated via $95\%$ hierarchical bootstrap confidence intervals.}
\end{figure}

\begin{figure}[h]
    \centering
    \includegraphics[width=1\linewidth]{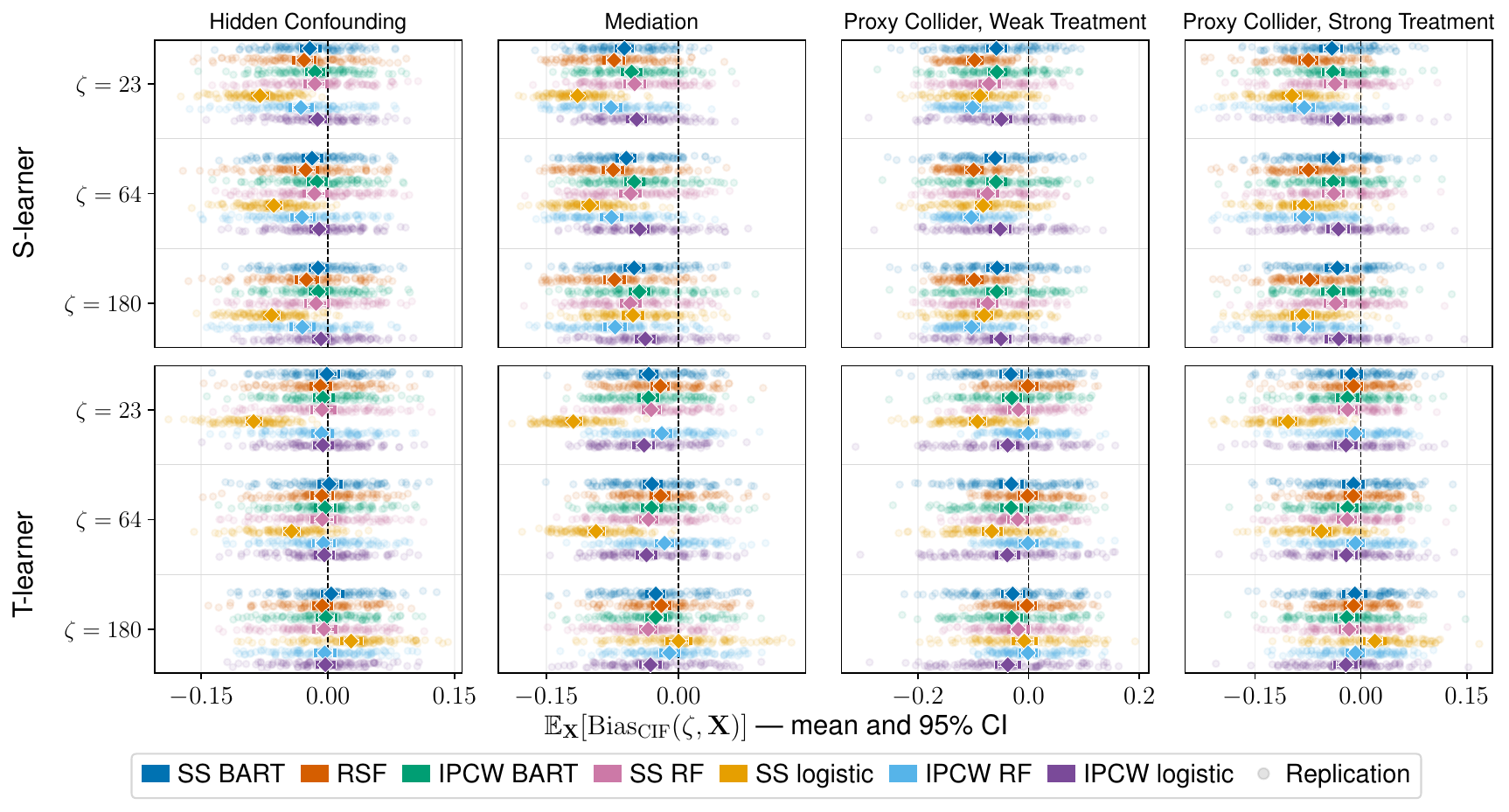} 
    \caption{Comparison of the survival data fitting procedure, metalearning strategy, and outcome base model. Causal error is measure via the normalized integrated absolute error on the CIF at the $10$, $50$ and $90$-th quantile time horizons. Each replication displays the average test set causal error, $\mathbb E_{\mathbf{X}}[\mathrm{Bias}_{\mathrm{CIF}}(\zeta, \mathbf{X})]$. Diamonds show hierarchical averages of test average causal error over replications within each DGP and then across DGPs for each causal scenario. Uncertainty is estimated via $95\%$ hierarchical bootstrap confidence intervals.}
    
\end{figure}

\begin{figure}[h]
    \centering
    \includegraphics[width=1\linewidth]{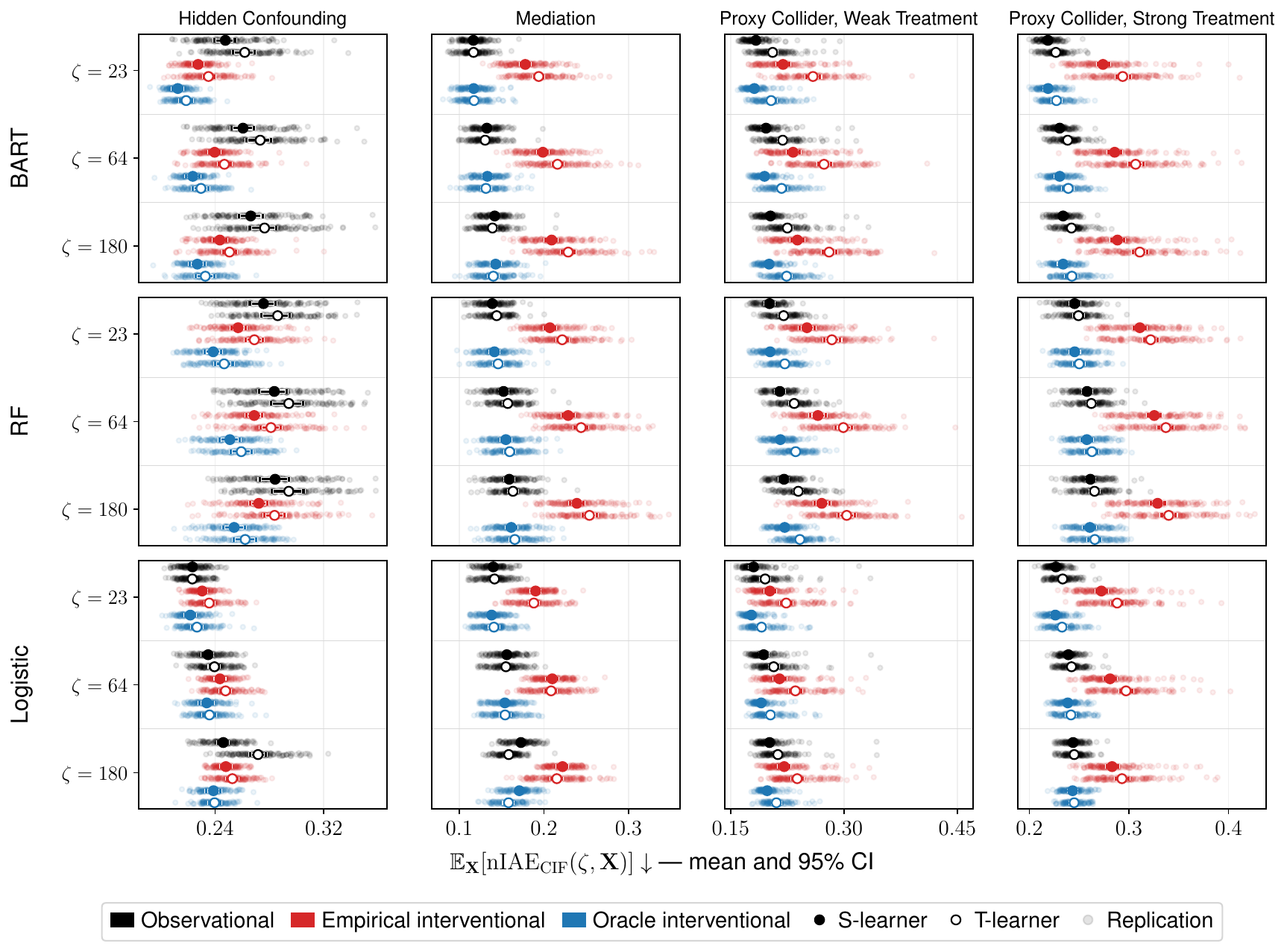} 
    \caption{Comparison of treatment randomization paradigms for generate training data across S-and T-learners implemented using SS and BART as outcome response model(s). Causal error is shown as signed bias error at the $10$, $50$ and $90$-th quantile time horizons. Each replication displays test set average causal error, $\mathbb E_{\mathbf{X}}[\mathrm{nIAE}_{\mathrm{CIF}}(\zeta, \mathbf{X})]$. Diamonds show hierarchical averages of test average causal error over replications within each DGP and then across DGPs for each causal scenario. Uncertainty is estimated via $95\%$ hierarchical bootstrap confidence intervals.}
    
\end{figure}

\begin{figure}[h]
    \centering
    \includegraphics[width=1\linewidth]{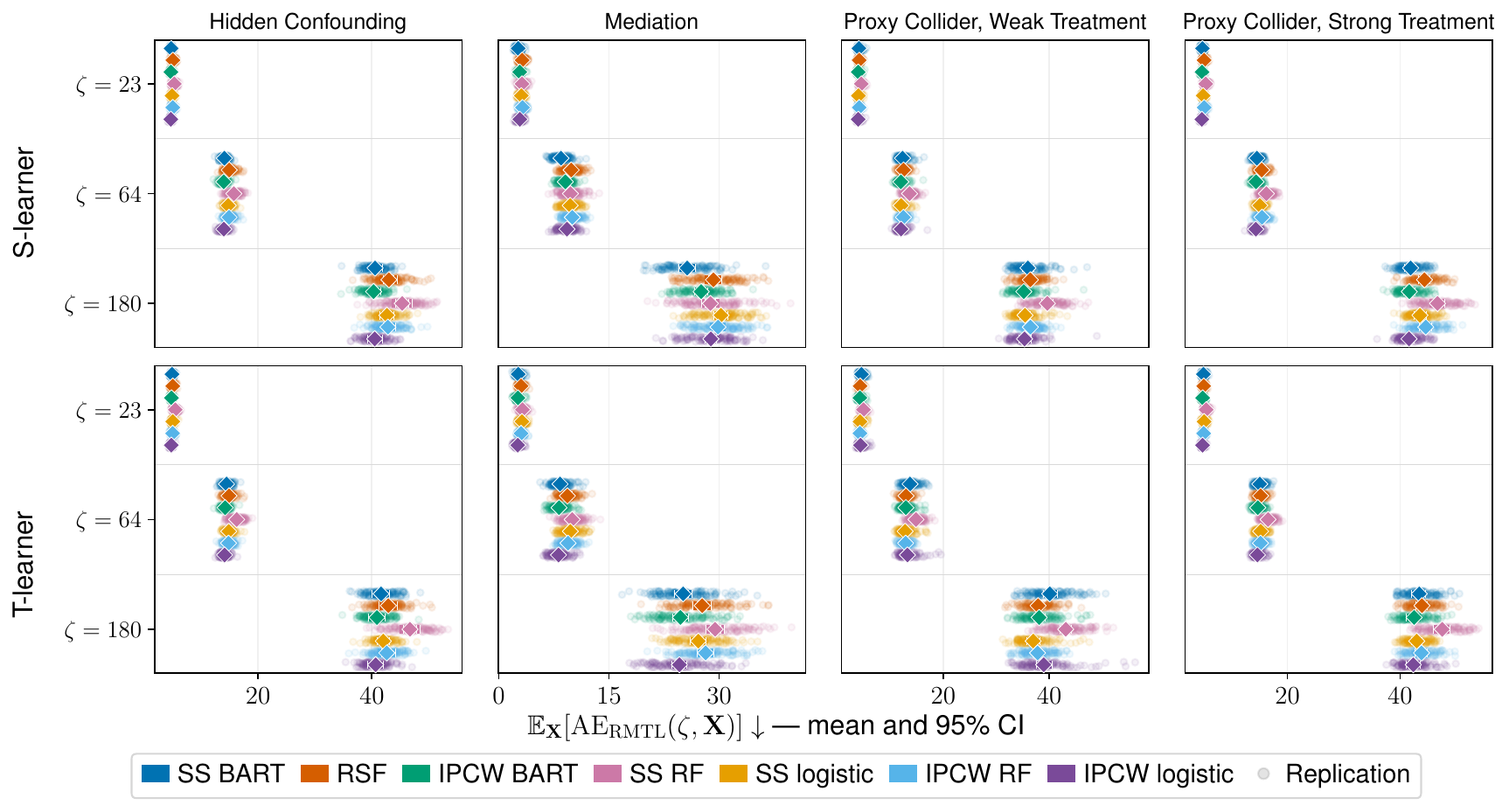}
    \caption{Comparison of the survival data fitting procedure, metalearning strategy, and outcome base model. Causal error is measure via the normalized integrated absolute error on the CIF at the $10$, $50$ and $90$-th quantile time horizons. Each replication displays the average test set causal error, $\mathbb E_{\mathbf{X}}[\mathrm{AE}_{\mathrm{RMTL}}(\zeta, \mathbf{X})]$. Diamonds show hierarchical averages of test average causal error over replications within each DGP and then across DGPs for each causal scenario. Uncertainty is estimated via $95\%$ hierarchical bootstrap confidence intervals.}
    
\end{figure}

\begin{figure}[h]
    \centering
    \includegraphics[width=1\linewidth]{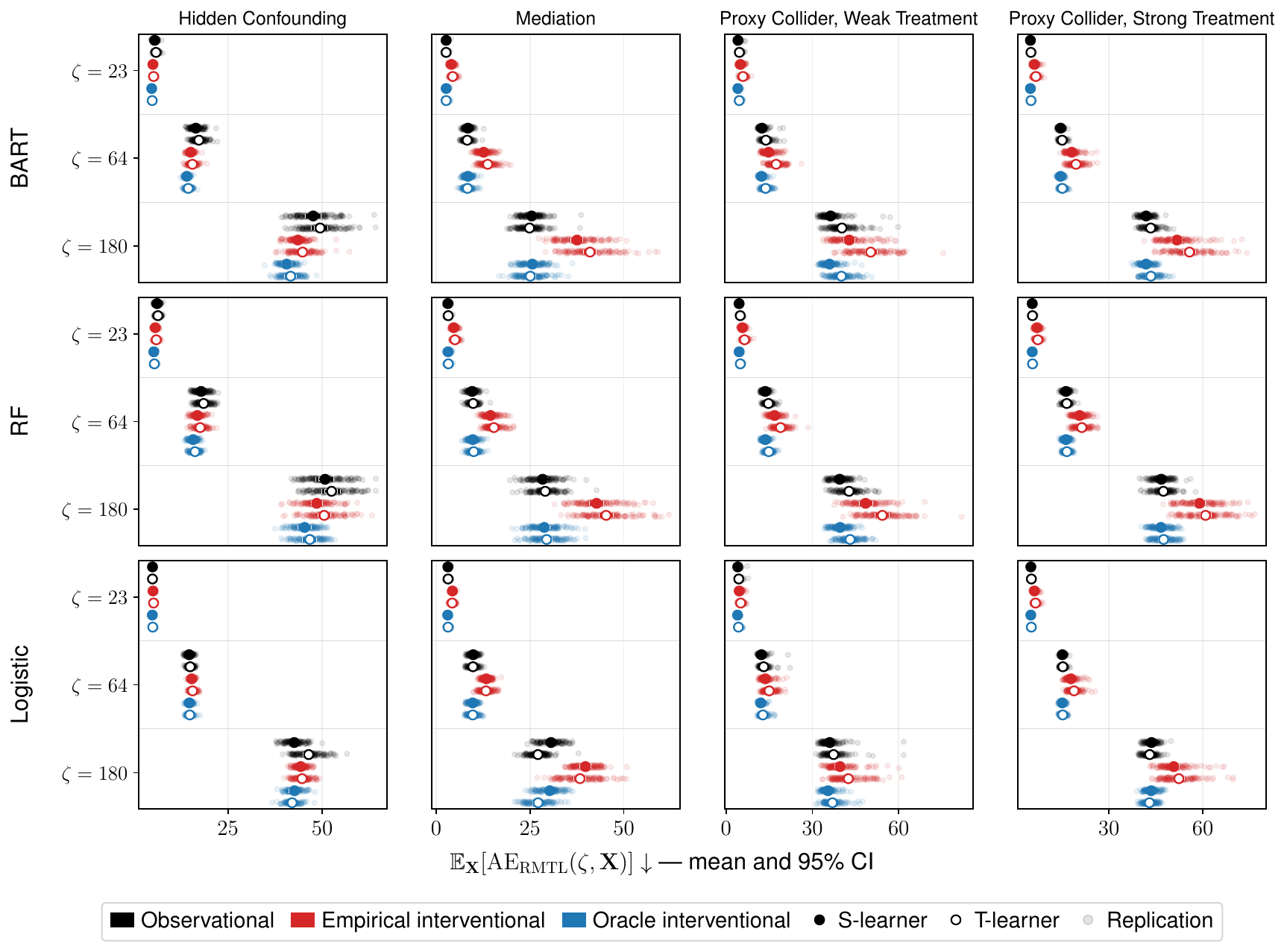}
    \caption{Comparison of treatment randomization paradigms for generate training data across S-and T-learners implemented using SS and BART as outcome response model(s). Causal error is shown as signed bias error at the $10$, $50$ and $90$-th quantile time horizons. Each replication displays test set average causal error, $\mathbb E_{\mathbf{X}}[\mathrm{AE}_{\mathrm{RMTL}}(\zeta, \mathbf{X})]$. Diamonds show hierarchical averages of test average causal error over replications within each DGP and then across DGPs for each causal scenario. Uncertainty is estimated via $95\%$ hierarchical bootstrap confidence intervals.}
    
\end{figure}

\clearpage
\newpage
\begingroup
\scriptsize
\setlength{\tabcolsep}{3pt}
\renewcommand{\arraystretch}{1.12}
\begin{longtable}{@{}lllrrrr@{}}
\caption{Predictive performance metrics and average test set causal error $\mathbb E_{\mathbf{X}}[\mathrm{Bias}_{\mathrm{CIF}}(\zeta, \mathbf{X})]$ at endpoint time horizon $\zeta=180$ by scenario and strategy. Values are point estimates, equally weighting five DGPs with 25 replications each. Bold marks the best mean within each scenario; CIF bias is judged by proximity to zero. Observational and interventional predictive scores use their respective test distributions.}\label{tab:predictive-performance-survival}\\
\toprule
Training data & Learner & Model & IBS $\downarrow$ & iAUC $\uparrow$ & C-index $\uparrow$ & $\mathbb E_{\mathbf{X}}[\mathrm{Bias}_{\mathrm{CIF}}(\zeta, \mathbf{X})]\to 0$ \\
\midrule
\endfirsthead
\toprule
Training data & Learner & Model & IBS $\downarrow$ & iAUC $\uparrow$ & C-index $\uparrow$ & $\mathbb E_{\mathbf{X}}[\mathrm{Bias}_{\mathrm{CIF}}(\zeta, \mathbf{X})]\to 0$ \\
\midrule
\endhead
\bottomrule
\endfoot
\addlinespace[5pt]
\multicolumn{7}{@{}l}{\textbf{Proximal confounding --- hidden confounder}} \\
\midrule
Observational & S & BART & 0.133 & 0.898 & 0.874 & 0.196 \\
Observational & S & RF & 0.14 & 0.887 & 0.862 & 0.191 \\
Observational & S & Logistic & 0.148 & \textbf{0.899} & \textbf{0.876} & 0.119 \\
Observational & T & BART & \textbf{0.133} & 0.896 & 0.872 & 0.21 \\
Observational & T & RF & 0.142 & 0.886 & 0.86 & 0.2 \\
Observational & T & Logistic & 0.148 & 0.898 & 0.874 & 0.246 \\
Oracle interventional & S & BART & 0.152 & 0.877 & 0.854 & -0.0116 \\
Oracle interventional & S & RF & 0.164 & 0.858 & 0.834 & -0.014 \\
Oracle interventional & S & Logistic & 0.169 & 0.881 & 0.856 & -0.0667 \\
Oracle interventional & T & BART & 0.15 & 0.875 & 0.854 & \textbf{0.00397} \\
Oracle interventional & T & RF & 0.167 & 0.857 & 0.831 & -0.00466 \\
Oracle interventional & T & Logistic & 0.165 & 0.875 & 0.855 & 0.0276 \\
Empirical interventional & S & BART & 0.153 & 0.878 & 0.854 & 0.0278 \\
Empirical interventional & S & RF & 0.166 & 0.852 & 0.823 & 0.0163 \\
Empirical interventional & S & Logistic & 0.167 & 0.894 & 0.87 & -0.0186 \\
Empirical interventional & T & BART & 0.153 & 0.873 & 0.848 & 0.0313 \\
Empirical interventional & T & RF & 0.17 & 0.847 & 0.817 & 0.0209 \\
Empirical interventional & T & Logistic & 0.166 & 0.886 & 0.862 & 0.0596 \\
\addlinespace[5pt]
\multicolumn{7}{@{}l}{\textbf{Distal mediation --- mediator adjusted}} \\
\midrule
Observational & S & BART & 0.133 & 0.872 & 0.85 & -0.057 \\
Observational & S & RF & 0.14 & 0.857 & 0.834 & -0.0588 \\
Observational & S & Logistic & 0.147 & 0.875 & 0.853 & -0.0564 \\
Observational & T & BART & 0.134 & 0.87 & 0.846 & -0.0288 \\
Observational & T & RF & 0.14 & 0.855 & 0.832 & -0.0366 \\
Observational & T & Logistic & 0.147 & 0.871 & 0.847 & -0.00557 \\
Oracle interventional & S & BART & \textbf{0.133} & 0.872 & 0.849 & -0.0504 \\
Oracle interventional & S & RF & 0.141 & 0.856 & 0.832 & -0.0547 \\
Oracle interventional & S & Logistic & 0.146 & \textbf{0.876} & \textbf{0.853} & -0.0518 \\
Oracle interventional & T & BART & 0.134 & 0.869 & 0.846 & -0.0259 \\
Oracle interventional & T & RF & 0.142 & 0.853 & 0.83 & -0.0345 \\
Oracle interventional & T & Logistic & 0.147 & 0.871 & 0.848 & \textbf{-1.32e-05} \\
Empirical interventional & S & BART & 0.161 & 0.838 & 0.815 & -0.146 \\
Empirical interventional & S & RF & 0.173 & 0.806 & 0.781 & -0.155 \\
Empirical interventional & S & Logistic & 0.173 & 0.861 & 0.838 & -0.14 \\
Empirical interventional & T & BART & 0.164 & 0.827 & 0.804 & -0.138 \\
Empirical interventional & T & RF & 0.176 & 0.8 & 0.775 & -0.143 \\
Empirical interventional & T & Logistic & 0.172 & 0.843 & 0.82 & -0.122 \\
\addlinespace[5pt]
\multicolumn{7}{@{}l}{\textbf{Latent confounder proxy --- weak treatment}} \\
\midrule
Observational & S & BART & 0.183 & 0.818 & 0.792 & -0.071 \\
Observational & S & RF & 0.196 & 0.799 & 0.773 & -0.0873 \\
Observational & S & Logistic & 0.196 & 0.823 & 0.796 & -0.096 \\
Observational & T & BART & 0.186 & 0.813 & 0.787 & -0.0416 \\
Observational & T & RF & 0.197 & 0.797 & 0.771 & -0.028 \\
Observational & T & Logistic & 0.197 & 0.819 & 0.792 & -0.0213 \\
Oracle interventional & S & BART & \textbf{0.183} & 0.819 & 0.794 & -0.0568 \\
Oracle interventional & S & RF & 0.196 & 0.801 & 0.775 & -0.0741 \\
Oracle interventional & S & Logistic & 0.195 & \textbf{0.823} & \textbf{0.797} & -0.0803 \\
Oracle interventional & T & BART & 0.185 & 0.816 & 0.79 & -0.0287 \\
Oracle interventional & T & RF & 0.197 & 0.8 & 0.773 & -0.019 \\
Oracle interventional & T & Logistic & 0.197 & 0.819 & 0.793 & \textbf{-0.00777} \\
Empirical interventional & S & BART & 0.2 & 0.785 & 0.761 & -0.16 \\
Empirical interventional & S & RF & 0.217 & 0.753 & 0.728 & -0.163 \\
Empirical interventional & S & Logistic & 0.21 & 0.811 & 0.786 & -0.168 \\
Empirical interventional & T & BART & 0.203 & 0.776 & 0.753 & -0.152 \\
Empirical interventional & T & RF & 0.221 & 0.748 & 0.722 & -0.149 \\
Empirical interventional & T & Logistic & 0.212 & 0.798 & 0.773 & -0.133 \\
\addlinespace[5pt]
\multicolumn{7}{@{}l}{\textbf{Latent confounder proxy --- standard treatment}} \\
\midrule
Observational & S & BART & 0.169 & 0.843 & 0.817 & -0.0372 \\
Observational & S & RF & 0.18 & 0.826 & 0.8 & -0.0392 \\
Observational & S & Logistic & 0.184 & 0.846 & 0.82 & -0.0856 \\
Observational & T & BART & 0.171 & 0.84 & 0.814 & -0.0135 \\
Observational & T & RF & 0.182 & 0.825 & 0.798 & -0.0194 \\
Observational & T & Logistic & 0.185 & 0.843 & 0.816 & 0.0143 \\
Oracle interventional & S & BART & \textbf{0.168} & 0.843 & 0.818 & -0.0332 \\
Oracle interventional & S & RF & 0.18 & 0.825 & 0.799 & -0.0356 \\
Oracle interventional & S & Logistic & 0.183 & \textbf{0.846} & \textbf{0.82} & -0.0822 \\
Oracle interventional & T & BART & 0.17 & 0.84 & 0.814 & \textbf{-0.00837} \\
Oracle interventional & T & RF & 0.182 & 0.823 & 0.798 & -0.0165 \\
Oracle interventional & T & Logistic & 0.184 & 0.842 & 0.816 & 0.0198 \\
Empirical interventional & S & BART & 0.193 & 0.803 & 0.778 & -0.197 \\
Empirical interventional & S & RF & 0.208 & 0.769 & 0.741 & -0.204 \\
Empirical interventional & S & Logistic & 0.205 & 0.831 & 0.805 & -0.216 \\
Empirical interventional & T & BART & 0.195 & 0.794 & 0.769 & -0.188 \\
Empirical interventional & T & RF & 0.212 & 0.763 & 0.733 & -0.192 \\
Empirical interventional & T & Logistic & 0.207 & 0.816 & 0.791 & -0.17 \\
\end{longtable}
\endgroup

\newpage

\begingroup
\scriptsize
\setlength{\tabcolsep}{3pt}
\renewcommand{\arraystretch}{1.12}
\begin{longtable}{@{}llrrrr@{}}
\caption{Predictive performance and and average test set causal error $\mathbb E_{\mathbf{X}}[\mathrm{nIAE}_{\mathrm{CIF}}(\zeta, \mathbf{X})]$ at endpoint time horizon $\zeta=180$ for oracle-interventional survival adaptations. Values are point estimates, equally weighting five DGPs with 25 replications each. Bold marks the best unrounded mean within each scenario.}\label{tab:performance-randomization}\\
\toprule
Method & Learner & IBS $\downarrow$ & iAUC $\uparrow$ & C-index $\uparrow$ & $\mathbb E_{\mathbf{X}}[\mathrm{nIAE}_{\mathrm{CIF}}(\zeta, \mathbf{X})]$ $\downarrow$ \\
\midrule
\endfirsthead
\toprule
Method & Learner & IBS $\downarrow$ & iAUC $\uparrow$ & C-index $\uparrow$ & $\mathbb E_{\mathbf{X}}[\mathrm{nIAE}_{\mathrm{CIF}}(\zeta, \mathbf{X})]$ $\downarrow$ \\
\midrule
\endhead
\bottomrule
\endfoot
\addlinespace[5pt]
\multicolumn{6}{@{}l}{\textbf{Proximal confounding --- hidden confounder}} \\
\midrule
IPCW BART & S & 0.15 & 0.879 & 0.856 & \textbf{0.226} \\
IPCW BART & T & \textbf{0.149} & 0.878 & 0.856 & 0.23 \\
IPCW RF & S & 0.156 & 0.867 & 0.845 & 0.241 \\
IPCW RF & T & 0.151 & 0.874 & 0.853 & 0.24 \\
IPCW logistic & S & 0.15 & 0.879 & 0.856 & 0.227 \\
IPCW logistic & T & 0.15 & 0.877 & 0.855 & 0.228 \\
RSF & S & 0.156 & 0.868 & 0.845 & 0.241 \\
RSF & T & 0.152 & 0.874 & 0.851 & 0.241 \\
SS BART & S & 0.152 & 0.877 & 0.854 & 0.227 \\
SS BART & T & 0.15 & 0.875 & 0.854 & 0.233 \\
SS RF & S & 0.164 & 0.858 & 0.834 & 0.254 \\
SS RF & T & 0.167 & 0.857 & 0.831 & 0.262 \\
SS logistic & S & 0.169 & \textbf{0.881} & \textbf{0.856} & 0.239 \\
SS logistic & T & 0.165 & 0.875 & 0.855 & 0.24 \\
\addlinespace[5pt]
\multicolumn{6}{@{}l}{\textbf{Distal mediation --- mediator adjusted}} \\
\midrule
IPCW BART & S & 0.134 & 0.873 & 0.851 & 0.154 \\
IPCW BART & T & 0.135 & 0.867 & 0.845 & 0.14 \\
IPCW RF & S & 0.141 & 0.862 & 0.84 & 0.168 \\
IPCW RF & T & 0.141 & 0.857 & 0.835 & 0.16 \\
IPCW logistic & S & 0.135 & 0.874 & 0.851 & 0.161 \\
IPCW logistic & T & 0.136 & 0.867 & 0.844 & \textbf{0.139} \\
RSF & S & 0.14 & 0.863 & 0.84 & 0.164 \\
RSF & T & 0.14 & 0.858 & 0.836 & 0.157 \\
SS BART & S & \textbf{0.133} & 0.872 & 0.849 & 0.143 \\
SS BART & T & 0.134 & 0.869 & 0.846 & 0.14 \\
SS RF & S & 0.141 & 0.856 & 0.832 & 0.161 \\
SS RF & T & 0.142 & 0.853 & 0.83 & 0.166 \\
SS logistic & S & 0.146 & \textbf{0.876} & \textbf{0.853} & 0.171 \\
SS logistic & T & 0.147 & 0.871 & 0.848 & 0.158 \\
\addlinespace[5pt]
\multicolumn{6}{@{}l}{\textbf{Latent confounder proxy --- weak treatment}} \\
\midrule
IPCW BART & S & \textbf{0.182} & 0.822 & 0.796 & \textbf{0.197} \\
IPCW BART & T & 0.184 & 0.818 & 0.792 & 0.215 \\
IPCW RF & S & 0.187 & 0.81 & 0.785 & 0.204 \\
IPCW RF & T & 0.188 & 0.808 & 0.783 & 0.213 \\
IPCW logistic & S & 0.182 & 0.822 & 0.796 & 0.198 \\
IPCW logistic & T & 0.184 & 0.817 & 0.791 & 0.22 \\
RSF & S & 0.187 & 0.81 & 0.785 & 0.204 \\
RSF & T & 0.188 & 0.809 & 0.783 & 0.213 \\
SS BART & S & 0.183 & 0.819 & 0.794 & 0.201 \\
SS BART & T & 0.185 & 0.816 & 0.79 & 0.224 \\
SS RF & S & 0.196 & 0.801 & 0.775 & 0.222 \\
SS RF & T & 0.197 & 0.8 & 0.773 & 0.242 \\
SS logistic & S & 0.195 & \textbf{0.823} & \textbf{0.797} & 0.198 \\
SS logistic & T & 0.197 & 0.819 & 0.793 & 0.211 \\
\addlinespace[5pt]
\multicolumn{6}{@{}l}{\textbf{Latent confounder proxy --- standard treatment}} \\
\midrule
IPCW BART & S & \textbf{0.167} & 0.845 & 0.82 & 0.233 \\
IPCW BART & T & 0.169 & 0.84 & 0.815 & 0.239 \\
IPCW RF & S & 0.173 & 0.831 & 0.808 & 0.249 \\
IPCW RF & T & 0.173 & 0.83 & 0.807 & 0.246 \\
IPCW logistic & S & 0.167 & 0.845 & 0.819 & \textbf{0.233} \\
IPCW logistic & T & 0.17 & 0.84 & 0.814 & 0.238 \\
RSF & S & 0.173 & 0.833 & 0.808 & 0.248 \\
RSF & T & 0.173 & 0.832 & 0.807 & 0.246 \\
SS BART & S & 0.168 & 0.843 & 0.818 & 0.234 \\
SS BART & T & 0.17 & 0.84 & 0.814 & 0.243 \\
SS RF & S & 0.18 & 0.825 & 0.799 & 0.261 \\
SS RF & T & 0.182 & 0.823 & 0.798 & 0.266 \\
SS logistic & S & 0.183 & \textbf{0.846} & \textbf{0.82} & 0.243 \\
SS logistic & T & 0.184 & 0.842 & 0.816 & 0.245 \\
\end{longtable}
\endgroup

\end{document}